%% file: arxiv.tex
\documentclass[10pt,twocolumn,letterpaper]{article}
\usepackage[cvprfinal]{cvpr27/cvpr}
\input{preamble}

\def\confName{CVPR}
\def\confYear{2027}
\title{VGGM-Nexus: Unified Visual Geometry-Grounded Model}
\author{%
Chen Zhao$^{1}$ \quad
Edgar Sucar$^{1}$ \quad
Zihang Lai$^{1}$ \quad
Eldar Insafutdinov$^{2}$\thanks{Work done while at the University of Oxford.} \quad
Yushi Lan$^{1}$ \quad
Andrea Vedaldi$^{1}$\\[2pt]
$^{1}$Visual Geometry Group, University of Oxford \qquad
$^{2}$FAR, Amazon\\[2pt]
{\normalsize\url{https://sailor-z.github.io/vggm-nexus/}}
}
\begin{document}
\maketitle
\input{sections/abstract}
\input{sections/introduction}
\input{sections/related_work}
\input{sections/method}
\input{sections/experiments}
\input{sections/conclusion}
\input{sections/acknowledgments}
{\small\bibliographystyle{cvpr27/ieeenat_fullname}
\bibliography{references}}
\input{sections/appendix_arxiv}
\end{document}

%% file: preamble.tex
\usepackage[T1]{fontenc}
\usepackage{mathtools}
\usepackage{microtype}
\usepackage{array}
\usepackage{multirow}
\usepackage{enumitem}
\usepackage{colortbl}
\usepackage{booktabs,adjustbox}

\definecolor{nexusblue}{HTML}{245B85}
\definecolor{nexusteal}{HTML}{167D8D}
\definecolor{nexusgray}{HTML}{F0F4F7}
\definecolor{rankonebg}{HTML}{9CC3E6}
\definecolor{ranktwobg}{HTML}{DCE9F6}
\definecolor{rankthreebg}{HTML}{FCF0B4}
\definecolor{notfairfg}{gray}{0.75}
\newcommand{\rankone}[1]{\cellcolor{rankonebg}#1}
\newcommand{\ranktwo}[1]{\cellcolor{ranktwobg}#1}

\newcommand{\notfair}[1]{\textcolor{notfairfg}{#1}} % shown for reference, not ranked
\DeclareRobustCommand{\rankkey}[2]{{\setlength{\fboxsep}{1pt}\colorbox{#1}{\strut #2}}}
\usepackage[pagebackref,breaklinks,colorlinks,allcolors=nexusblue]{hyperref}
\newcommand{\method}{VGGM-Nexus\xspace}
\newcommand{\omegaModel}{VGGT-$\Omega$\xspace}

\newcommand{\uv}{\mathbf{u}}
\newcommand{\blank}{\phantom{00.00}}
\newcommand{\todo}[1]{{\color{red}[TODO\@: #1]}} % Remove all \todo{} before submission.

\newcommand{\role}[1]{} % Paragraph roles remain editable in source, hidden in paper.

\makeatletter
\renewcommand{\paragraph}{%
  \@startsection{paragraph}{4}%
  {\z@}{-0.5em}{-0.5em}%
  {\normalfont\normalsize\bfseries}%
}
\makeatother

%% file: sections/abstract.tex
\begin{abstract}
Visual geometry-grounded transformers provide a powerful foundation for spatial perception by reconstructing 3D scenes in a feed-forward manner.
However, most existing approaches target static scenes and cannot be applied to dynamic reconstruction.
Recent extensions include dynamic scenes but remain computationally inefficient for point tracking or dense high-resolution reconstruction.
To address these gaps, we introduce \textbf{\method}, an efficient and unified visual geometry-grounded model.
\method builds upon a new query-based paradigm that predicts a patch of 3D points from a root query at a specified target time.
To achieve this, we introduce a sparse-to-dense prediction head that enables efficient prediction through two mechanisms: point-to-patch expansion, which progressively upsamples sparse queries into a dense point field; and target attention, which retrieves time-specific evidence from the selected observation.
Using only public datasets, \method achieves leading accuracy and computational efficiency while remaining competitive with task-specific methods, as demonstrated by extensive experiments on 3D point tracking, camera pose estimation, multi-view reconstruction, and depth estimation.
\vspace{-5pt}
\end{abstract}

%% file: sections/introduction.tex
\section{Introduction}%
\label{sec:introduction}

\begin{figure}[t]
\centering
\includegraphics[width=\linewidth]{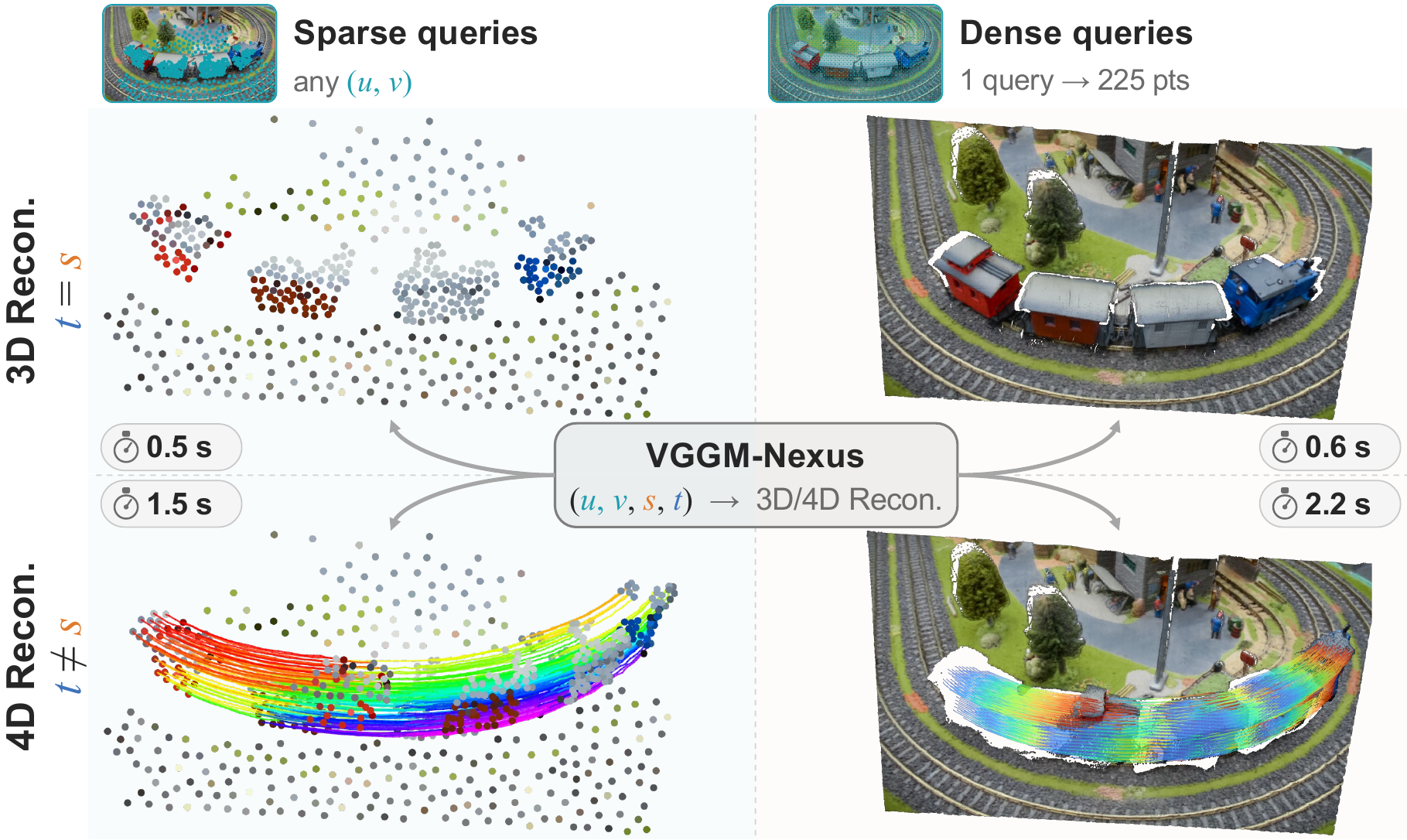}
\caption{\textbf{Efficient and unified visual geometry-grounded reconstruction.}
Through a new point-to-patch querying paradigm, \method efficiently supports multiple tasks within a single model, including static 3D reconstruction and dynamic 4D reconstruction at both sparse and dense levels.}
\label{fig:concept}
\vspace{-5pt}
\end{figure}

Visual geometry-grounded transformers~\citep{wang25vggt,wang26vggt-omega,yang24depthv2,lin25depth} have emerged as a powerful paradigm for spatial perception, jointly recovering 3D geometry and camera poses in a single feed-forward pass.
By learning multi-view representations from large-scale data, these models enable accurate and generalizable geometric reconstruction without relying on handcrafted pipelines~\citep{lowe2004distinctive,zhao2019nm} or costly per-scene optimization~\citep{schonberger16structure-from-motion}.
Despite their success, most existing approaches~\citep{han25d2ust3r,wang25vggt,wang26vggt-omega,lin25depth,wang26pi3} focus primarily on static 3D reconstruction, without modeling scene dynamics.
Extending these capabilities to dynamic scenes requires not only recovering geometry at individual timestamps, but also establishing how the same physical 3D points evolve over time.
This necessitates unified models that jointly support static geometric reconstruction and dynamic 3D point tracking.

In this context, recent efforts have extended feed-forward reconstruction to dynamic scenes. One line of work~\citep{sucar25dynamic,sucar26v-dpm,luo264rc} performs dense prediction by reconstructing time-dependent geometry for entire frames.
These methods inherently lack the flexibility of sparse querying, leading to redundant computation over the full scene when only sparse points need to be reconstructed or tracked.
In contrast, query-based approaches~\citep{zhang26efficiently,chen2026uniquery4r,fradlin26arrow} predict the 3D positions of individual query points at specified target times, enabling efficient sparse prediction.
However, pointwise decoding incurs substantial computational overhead when tracking large numbers of points or reconstructing dense, high-resolution geometry.
Therefore, efficient prediction across multiple applications remains a key challenge.

To address this issue, we introduce \textbf{\method}, a unified visual geometry-grounded model that efficiently and accurately supports both static reconstruction and dynamic tracking at sparse and dense levels.
Specifically, in contrast to point-to-point querying, we propose a new \emph{point-to-patch querying} paradigm, in which a single source-anchored root query predicts a whole local patch of 3D points at a target time.
By sharing computation within each patch, this paradigm avoids redundancy while retaining the flexibility of a query-based mechanism, naturally accommodating different prediction densities: individual root queries provide sparse points, while spatially tiled queries enable dense prediction.
We realize this paradigm by introducing a new \emph{sparse-to-dense prediction} (SDP) head that combines two design ideas.
First, \emph{point-to-patch expansion} progressively transforms each root query into a spatially organized set of dense point predictions.
This expansion starts from root query features sampled at its source frame and hierarchically incorporates fine-grained evidence from the source frame to distinguish neighboring child queries.
% This expansion requires additional cues, as child queries inherit shared parent features that alone cannot distinguish local geometry.
% Therefore, we progressively inject source-frame features into the queries, providing location-specific geometric information and thus facilitating fine-grained prediction.
Second, \emph{target attention} restricts cross-attention to features of the requested target frame, rather than attending to all input frames as in~\citep{zhang26efficiently,fradlin26arrow}. Since the encoder~\citep{wang26vggt-omega} has already integrated information across input views through global attention, the target-frame features retain multi-view context, allowing effective temporal querying at reduced computational cost. Together, these mechanisms enable efficient sparse and dense geometric prediction through the shared SDP head.

We conduct extensive experiments on computational efficiency, 3D point tracking, multi-view reconstruction, camera pose estimation, and depth estimation. The results demonstrate that \method combines superior inference speed with strong accuracy across these tasks, while remaining competitive with task-specific methods.

Our main contributions are summarized as follows:
\begin{itemize}
    \item We introduce \emph{\method}, a unified model that enables efficient and accurate geometric prediction across multiple tasks within a single framework.
    \item We propose a new \emph{point-to-patch querying} paradigm that predicts a patch of 3D points from a single root query, achieving flexible sparse and dense reconstruction.
    \item We develop an \emph{SDP} head that hierarchically expands points to patches with target attention and source fusion, facilitating fine-grained modeling at reduced cost.
\end{itemize}

%% file: sections/related_work.tex
\section{Related Work}%
\label{sec:related}

\paragraph{Multi-view reconstruction.}
Multi-view 3D reconstruction has been a fundamental problem in computer vision for decades, playing a critical role in applications such as spatial mapping and scene understanding.
Traditional approaches~\citep{schonberger16structure-from-motion,mur-artal15orb-slam,zhao2021progressive} rely on handcrafted designs, typically assuming static scenes and involving computationally expensive optimization. More recently, feed-forward models~\citep{wang24dust3r,leroy24grounding,yang25fast3r,wang25vggt,wang26vggt-omega} have emerged as a learning-based alternative, directly predicting 3D geometry from learned multi-view representations.
% Among these, DUSt3R~\citep{wang24dust3r} pioneers point-map regression from image pairs.
% VGGT~\citep{wang25vggt} and \omegaModel~\citep{wang26vggt-omega} further extend this paradigm to multiple views, jointly predicting geometric attributes such as camera poses, depth, and point maps through shared transformers.
These models primarily focus on static 3D geometry in the form of per-frame reconstruction, without explicitly modeling its temporal evolution. This limits their applicability in the real world, where dynamic scenarios are ubiquitous.

\paragraph{Dynamic geometry and motion modeling.}
Extending geometric reconstruction to dynamic scenes requires jointly recovering scene structure and motion over time.
Some dedicated tracking methods~\citep{xiao25spatialtrackerv2,feng25st4rtrack,lan26track4d,karaev25cotracker3,jain2026trackeverything} estimate point trajectories across time, building on reconstructed geometry.
While effective in dynamic scenes, these approaches are tailored to specific applications and do not provide a unified framework for diverse geometric reconstruction tasks. In parallel, recent efforts~\citep{sucar25dynamic,sucar26v-dpm,luo264rc,lin26sm4rt} have explored unified geometry and motion prediction, explicitly yielding dense geometry across timestamps through time-dependent representations. Nevertheless, such a dense prediction mechanism inherently requires full-frame reconstruction even for sparse tracking, incurring unnecessary computational overhead in downstream applications such as object-level motion analysis~\citep{huang2025segment} and robotic manipulation~\citep{bharadhwaj2024track2act,xu2024flow}.

\paragraph{Query-based feed-forward models.}
In this context, query-based reconstruction~\citep{zhang26efficiently,fradlin26arrow,chen2026uniquery4r} offers a promising alternative by predicting 3D geometry at specified spatial locations and target times, avoiding full-frame prediction for sparse queries. By reusing the shared scene context, these approaches enable efficient sparse tracking with lightweight query decoders. However, decoding each point independently incurs a substantial computational cost when scaling to dense, high-resolution reconstruction.
As will be demonstrated in our experiments, inference can take tens to hundreds of seconds, hindering their practical use in detailed scene modeling and understanding. To tackle this issue, we present VGGM-Nexus, built upon a new point-to-patch querying paradigm that simultaneously yields a patch of dense points from a single root via a sparse-to-dense prediction head. It enables efficient modeling of static structure and temporal evolution at both sparse and dense levels.

%% file: sections/method.tex
\begin{figure*}[t]
\centering
\includegraphics[width=\textwidth]{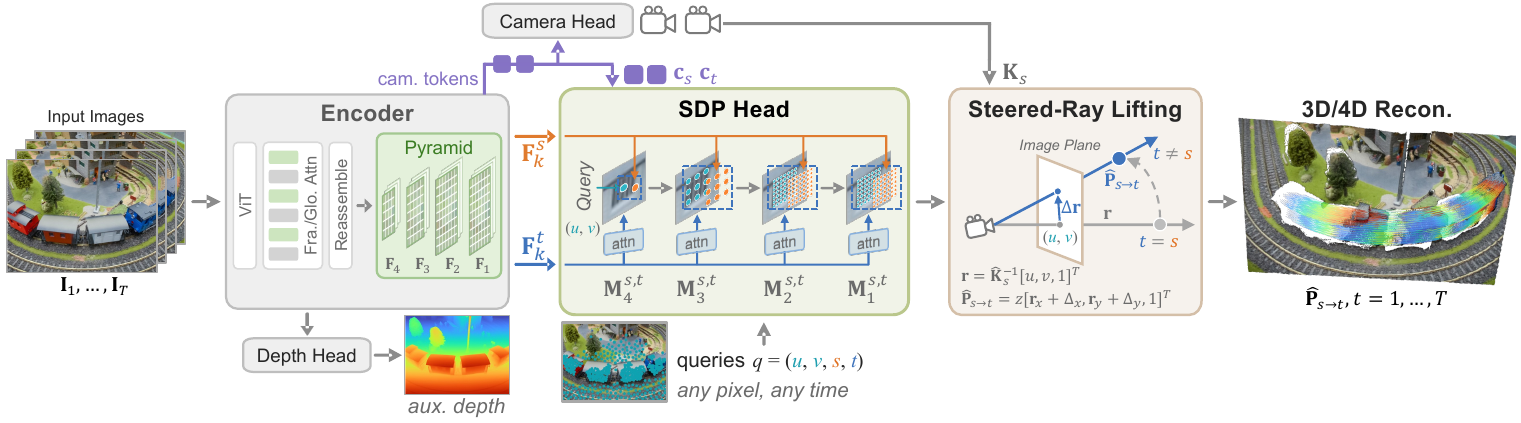}
\caption{\textbf{Overview of \method.}
An encoder produces multi-view pyramid features and camera tokens.
Given a source point and a target time, an SDP head progressively expands a source-initialized root query into a local patch through target-frame cross-attention and hierarchical source-frame fusion.
Each target-time 3D point is parameterized as a depth and two source-ray offsets.
By varying the source locations and target times, the SDP head efficiently unifies static and dynamic reconstruction, from sparse points to dense pointmaps.}%
\label{fig:pipeline}
\vspace{-5pt}
\end{figure*}

\section{Method}%
\label{sec:method}

\cref{fig:pipeline} illustrates the overall pipeline of \method, a unified model for visual geometry-grounded reconstruction, which we describe below.

\subsection{Preliminaries}%
\label{sec:preliminaries}

\newcommand{\image}{\mathbf{I}}

\paragraph{Problem formulation and motivation.}
Given multiple RGB images $\mathcal{I}=\{\mathbf{I}_i\}_{i=1}^{T}, \ \mathbf{I}_i\in\mathbb R^{H\times W\times 3}$ as input, our goal is to predict the 3D locations of certain image pixels over time.
Many feed-forward models~\citep{sucar25dynamic,sucar26v-dpm,luo264rc} operate on a full-frame basis, training a network $f_\theta$ to a pointmap as 
\begin{equation}
\label{eq:full_frame}
\hat{\mathbf{P}}_{s\rightarrow t}
=
f_{\theta}(\mathbf{F}_s, s, t|\mathcal{F})
\in \mathbb{R}^{N\times 3}, \ N=HW, 
\end{equation}
where $\hat{\mathbf{P}}_{s\rightarrow t}$ gives the 3D locations of the source frame $s$, at the time of the target frame $t$, and the features $\mathcal{F}$ are extracted by a pretrained multi-view image encoder. While effective for dense reconstruction, this formulation entails unnecessary full-frame computation even when only a small number of 3D points are requested. This has motivated query-based mechanisms~\citep{zhang26efficiently,fradlin26arrow} that predict individual 3D points, each identified by its source frame $s$ and its source location $(u,v) \in \mathbb{R}^2$.
Given these, the network outputs the 3D location of each query as:
\begin{equation}
\label{eq:query}
\hat{\mathbf{p}}_{s\rightarrow t}
= g_{\theta}(u,v,s,t|\mathcal{F}) \in\mathbb R^{3}.
\end{equation}
This formulation is efficient for sparse prediction as each query computes only one of the $N$ points in $\hat{\mathbf{P}}_{s\rightarrow t}$, without reconstructing the entire pointmap. However, the computational cost of point-to-point decoding in \cref{eq:query} grows with the number of queries, making it less suitable for dense high-resolution reconstruction. To address these complementary limitations, we introduce a new unified paradigm. Our key insight is that the features computed for a query at $(u,v)$ can also inform the decoding of neighbors without rerunning the decoder. This suggests a point-to-patch formulation as
\begin{equation}
\label{eq:query_ours}
\{\hat{\mathbf{p}}^{j}_{s\rightarrow t}\}^{K}_{j=1}
= h_{\theta}(u,v,s,t|\mathcal{F}) \in\mathbb R^{K \times 3},
\end{equation}
where $K\ll N$ denotes the number of points in the local patch centered at the query location $(u,v)$. By sharing computation across points within a patch, our paradigm reduces decoding costs for dense reconstruction while retaining the flexibility of sparse querying.

\paragraph{Shared encoder.}
To compute the features $\mathcal{F}$, we use the pretrained encoder of \omegaModel~\citep{wang26vggt-omega}.
It processes all observations jointly and extracts multi-scale features shared across root queries.
For each frame $i$, we obtain a four-level feature pyramid as
\begin{equation}
\mathcal{F}^{\text{pm}}_i=\{\mathbf{F}_4^i,\mathbf{F}_3^i,\mathbf{F}_2^i,\mathbf{F}_1^i\},\qquad
\mathbf{F}_k^{i}\in\mathbb R^{H_k\times W_k\times C}.
\label{eq:pyramid}
\end{equation}
Notably, the encoder is run once for all input images, and the resulting features are reused across queries without additional encoding.
We keep the camera tokens $\{\mathbf{c}_1, \mathbf{c}_2, \dots, \mathbf{c}_T\}$ produced by the encoder for the subsequent SDP head and camera pose prediction.

\subsection{Sparse-to-Dense Prediction Head}%
\label{sec:sdp}

\begin{figure*}[t]
\centering
\includegraphics[width=\linewidth]{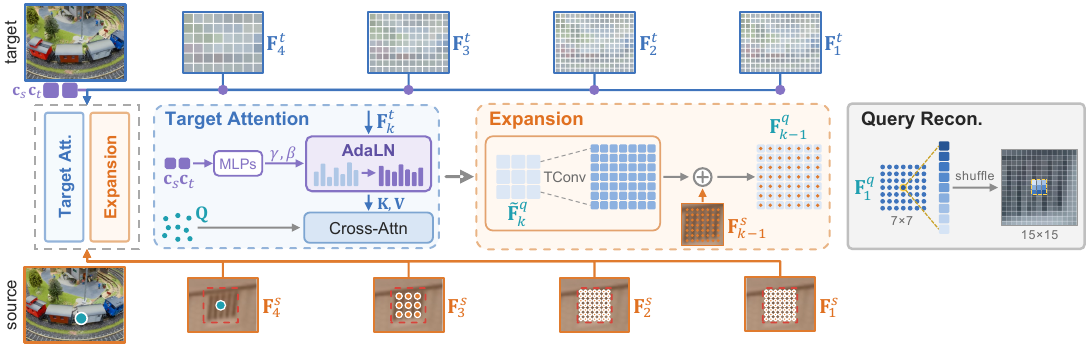}
\caption{\textbf{SDP head.}
A root query is progressively expanded through hierarchical upsampling and source-frame feature fusion.
To model scene dynamics, we retrieve temporal information via target-frame cross-attention.
Each root query results in a $15\times15$ patch of 3D points.}%
\label{fig:sdp}
\vspace{-5pt}
\end{figure*}

Feed-forward models often decode dense attributes such as depth with the dense prediction transformer (DPT) head~\citep{ranftl21vision,yang24depth,yang24depthv2,wang25vggt}.
While effective for dense decoding, DPT is inefficient when only sparse predictions are needed.
We thus introduce a sparse-to-dense prediction head (\cref{fig:sdp}) that decodes individual root queries into local patches, efficiently supporting both sparse and dense reconstruction. In this context, a plausible approach is to directly regress a patch of 3D points from the feature token representing the corresponding source-image region, but this one-step regression lacks local information and underperforms (\cref{sec:exp_ablation}).
This motivates a hierarchical point-to-patch decoder that progressively incorporates fine-grained features. Given a source position $(u,v)$, we initialize the root query from the coarsest source-frame features $\mathbf{F}_4^s$ as $\mathbf{q}_{4}^s=\mathcal{B}(\mathbf{F}_4^s, [u, v])$, where $\mathcal{B}$ denotes bilinear sampling.
The query is then efficiently expanded through target-frame cross-attention and hierarchical upsampling with source-frame fusion.

\paragraph{Target-frame cross-attention.}
To predict the 3D position of a source point at target time $t$, the decoder must retrieve information from the target frame.
Existing query-based methods~\citep{zhang26efficiently,fradlin26arrow} attend to all $T$ input frames, which is expensive.
Since our encoder~\citep{wang26vggt-omega} already fuses information across views through global attention, we let the decoder attend only to the target frame. This reduces the attention cost from $\mathcal{O}(TQ_kH_kW_k)$ to $\mathcal{O}(Q_kH_kW_k)$, where $Q_k$ denotes the number of queries and $H_k\times W_k$ indicates the resolution of the target features at pyramid level $k$. Notably, the target features $\mathbf{F}_k^t$ are encoded in the target frame~\citep{wang26vggt-omega}, whereas 3D points are decoded in the source frame (\cref{sec:dynamic_points}). To account for the camera motion between source and target, we modulate $\mathbf{F}_k^{t}$ with AdaLN~\citep{peebles23scalable,sucar26v-dpm}, conditioned on the camera tokens:
\begin{align}
    & \mathbf{M}^{s,t}_k =
    (1+\boldsymbol{\gamma}^{s,t}_k)
    \odot \operatorname{LN}(\mathbf{F}^t_k)
    +\boldsymbol{\beta}^{s,t}_k,
    \nonumber \\
    & (\boldsymbol{\gamma}^{s,t}_k,\boldsymbol{\beta}^{s,t}_k)=\operatorname{MLP}(\mathbf{c}_s,\mathbf{c}_t).
    \label{eq:condition}
\end{align}
The query features $\mathbf{F}^{q}_k\in\mathbb{R}^{Q_k\times C}$ are then updated by using a cross-attention block~\citep{vaswani17attention} that attends to $\mathbf{M}^{s,t}_k$ as
\begin{align}
    \mathbf{Q}_k &= \mathbf{F}^{q}_k + \operatorname{MHA}
    \left(\operatorname{LN}(\mathbf{F}^{q}_k),
    \mathbf{M}^{s,t}_k,
    \mathbf{M}^{s,t}_k\right), \nonumber\\
    \widetilde{\mathbf{F}}^{q}_k &= \mathbf{Q}_k +
    \operatorname{FFN}
    \left(\operatorname{LN}(\mathbf{Q}_k)\right).
    \label{eq:attention}
\end{align}
Note that each root query is decoded independently.
We deliberately omit self-attention across queries, as used in~\citep{luo264rc}, to ensure that each query prediction is independent of the other queries in the input set.

\paragraph{Upsampling with source-frame fusion.}
To enable the point-to-patch expansion, we upsample queries to a denser grid of child queries using transposed convolutions~\citep{zeiler2010deconvolutional,long15fully}:
\begin{equation}
\widetilde{\mathbf{F}}^{q}_{k-1}
= \operatorname{TConv}_{k}
(\widetilde{\mathbf{F}}^{q}_{k}).
\end{equation}
Applied hierarchically, these grow the query grid as $1\times1 \rightarrow 3\times3 \rightarrow 7\times7$, followed by a final stage without upsampling.
However, such expansion yields child queries that inherit shared parent features, which do not suffice to distinguish local geometric variations. Consequently, neighboring queries may produce similar predictions despite differences in the underlying structure. To tackle this issue, we inject source-frame features into the expanded queries as
\begin{align}
    \mathbf{F}^{q}_{k-1} &=
    \widetilde{\mathbf{F}}^{q}_{k-1}
    +\mathbf{W}_k\mathcal{B}
    \left(\mathbf{F}^s_{k-1},\mathbf{U}_{k-1}\right),
    \label{eq:fusion}
\end{align}
where $\mathbf{U}_{k-1}$ are the source-frame coordinates of the queries and $\mathbf{W}_k$ is a learned linear projection.
The resulting queries are thus aware of location-specific source features and subsequently attend to the target frame via \cref{eq:attention} at the next level.
At the finest level, a lightweight projection followed by pixel shuffling maps each of the $49$ queries to nine 3D points, yielding $441$ predictions over a $15\times15$ source-image patch (see the supplementary material for how overlaps are handled).
Hence, a single root query yields a dense $15\times15$ patch of 3D points, which is much more efficient than individual pointwise querying.

\subsection{Steered-Ray Lifting}%
\label{sec:dynamic_points}

To recover time-dependent 3D geometry, existing approaches often predict dynamic 3D coordinates~\citep{sucar26v-dpm,fradlin26arrow,zhang26efficiently} or 3D offsets~\citep{luo264rc}. However, such a formulation does not explicitly exploit the geometric constraints provided by the source camera. Conversely, conventional depth-based lifting~\citep{wang26vggt-omega,yang24depthv2,lin25depth} leverages camera geometry but constrains reconstructed points to their source viewing rays, making it unsuitable for modeling dynamic scenarios. In this context, we introduce a camera-aware parameterization via steered-ray lifting. Given a source pixel $\boldsymbol{u}=(u,v)$ and the predicted intrinsics $\widehat{\mathbf{K}}_s$, the normalized viewing ray is defined as
\begin{equation}
    \mathbf{r}_s(\boldsymbol{u}) =
    \widehat{\mathbf{K}}_s^{-1}
    \begin{bmatrix}u & v & 1\end{bmatrix}^{\top}.
    \label{eq:source_ray}
\end{equation}
A static point lies on this ray and is determined by its depth, but a moving point may leave the ray at target time $t$. We thus parameterize each 3D point, in source-camera coordinates, by a time-dependent depth $z_{s,t}$ and offsets $(\Delta_x,\Delta_y)$ that shift the ray within the normalized image plane:
\begin{equation}
    \widehat{\mathbf{p}}_{s\rightarrow t}(\boldsymbol{u})
    =z_{s,t}
    \begin{bmatrix}
        r_{s,x}(\boldsymbol{u})+\Delta_x\\
        r_{s,y}(\boldsymbol{u})+\Delta_y\\
        1
    \end{bmatrix}.
    \label{eq:point}
\end{equation}
Source-time geometry and target-time positions are thus expressed in a common coordinate system, independent of the target camera motion.
Querying different target times directly yields the trajectory $\{\widehat{\mathbf{p}}_{s\rightarrow t}(\boldsymbol{u})\}_{t=1}^{T}$ of the same physical point, which can be transformed into world or target coordinates using the predicted camera extrinsics.

\subsection{Training and Inference}%
\label{sec:training}

\paragraph{Training.}
Following~\citep{wang26vggt-omega}, we predict a confidence score $c_i$ for each reconstructed 3D point and supervise the predictions using a confidence-weighted loss:
\begin{equation}
    \mathcal{L}_{\mathrm{point}} =\frac{1}{N}
\sum_{i=1}^{N}(
    c_i\left\|
    \widehat{\mathbf{p}}_i-\mathbf{p}_i^*
    \right\|_2
    -\alpha\log c_i),
    \label{eq:pointloss}
\end{equation}
where $\mathbf{p}_i^*$ denotes the ground-truth 3D point.
We also add the point-gradient, auxiliary depth, camera, and feature-matching losses from~\citep{wang26vggt-omega}, obtaining the objective:
\begin{align}
    \mathcal{L} =
    \mathcal{L}_{\mathrm{point}}
    +\mathcal{L}_{\nabla P}
    +\mathcal{L}_{\mathrm{depth}}
    +\mathcal{L}_{\mathrm{cam}}
    +\mathcal{L}_{\mathrm{match}}.
    \label{eq:loss}
\end{align}
The auxiliary depth loss is applied to a training-only \omegaModel{} depth head to stabilize training. At inference, \method uses a single SDP head for all reconstruction tasks, with the camera parameters predicted by the camera head.

\paragraph{Inference.}
The shared SDP head supports different tasks by varying the source query locations and target times.
For sparse reconstruction, we place root queries at the requested source locations and extract their center predictions at the target time.
For dense reconstruction, we partition each frame into non-overlapping tiles, apply zero-padding where necessary, and assign a root query to each tile to predict its local geometry.

%% file: sections/experiments.tex
\section{Experiments}%
\label{sec:experiments}

\subsection{Experimental Setup}

\paragraph{Implementation details.}
We initialize the encoder from the pretrained 1B \omegaModel{}.
DINOv3~\citep{simeoni2025dinov3} remains frozen throughout training, while the other encoder components are trained jointly with the SDP head.
Each target-frame cross-attention module comprises four attention layers, and hierarchical upsampling employs $3\times3$ transposed convolutions with stride $2$.
During training, we randomly sample $2$--$24$ images.
Optimization uses AdamW~\citep{loshchilov2017fixing} with a linear warm-up over $2{,}000$ steps followed by cosine learning-rate decay.
The peak learning rates are set to $5\times10^{-5}$ for the pretrained modules and $2\times10^{-4}$ for the SDP head.
% The encoder is frozen for the first $4{,}000$ steps, followed by a $2{,}000$-step learning-rate warm-up.
We train \method for $200{,}000$ steps on 32 GH200 GPUs.

\paragraph{Training datasets.}
Unlike some previous methods such as D4RT~\citep{zhang26efficiently} that leverage large-scale internal training data, we train \method exclusively on publicly available datasets: ScanNet++~\citep{yeshwanth23scannet}, BlendedMVS~\citep{yao20blendedmvs}, TartanAir~\citep{wang20tartanair}, MVS-Synth~\citep{huang18deepmvs}, WildRGB-D~\citep{xia24rgbd}, DL3DV~\citep{ling23dl3dv-10k}, Hypersim~\citep{roberts21hypersim}, Mid-Air~\citep{fonder19mid-air}, Structured3D~\citep{zheng2020structured3d}, Aria Synthetic Environments~\citep{avetisyan2024scenescript}, Waymo~\citep{sun20scalability}, Dynamic Replica~\citep{karaev23dynamicstereo}, Kubric~\citep{greff22kubric}, SynthVerse~\citep{zhao26synthverse}, PointOdyssey~\citep{zheng23pointodyssey}, Syn4D~\citep{jiang26syn4d}, Stereo4D~\citep{jin24stereo4d,zhang2026molmomotion}, OmniWorld-Game~\citep{zhou26omniworld}, Spring~\citep{mehl23spring}, nuScenes~\citep{caesar2020nuscenes}, VKITTI2~\citep{cabon20virtual,gaidon16virtual}, and Schlepp~\citep{engstler2026schlepp}.
For OmniWorld-Game, we lift 2D pseudo-annotated point tracks~\citep{harley25alltracker} to 3D using GT depth and cameras.
For VKITTI2 and Spring, we derive 3D tracks from GT optical flow, depth, and cameras.
For Waymo and nuScenes, we use observed LiDAR points as source geometry and rigid-object bounding-box annotations to approximate their corresponding 3D positions across frames.
Please refer to the supplementary material for more details on data processing.

\subsection{Efficiency}%
\label{sec:exp_efficiency}

\begin{figure}[t]
\centering
\begin{subfigure}[t]{0.49\linewidth}
\centering
\includegraphics[width=\linewidth]{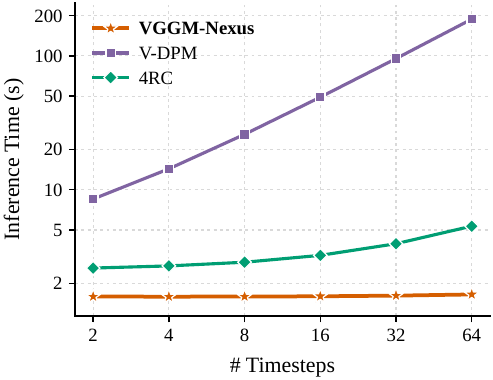}
\caption{}%
\label{fig:efficiency_timesteps}
\end{subfigure}
\begin{subfigure}[t]{0.49\linewidth}
\centering
\includegraphics[width=\linewidth]{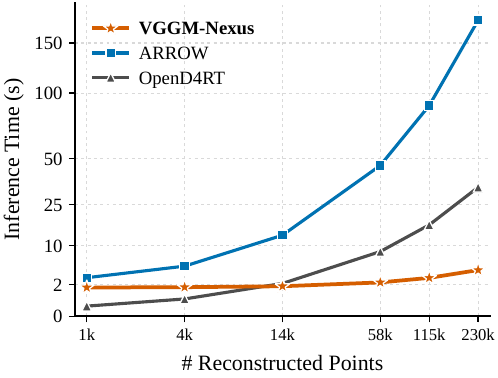}
\caption{}%
\label{fig:efficiency_queries}
\end{subfigure}
\caption{\textbf{Inference time.}
Experiments are conducted on a GH200 GPU with $64$ frames at a resolution of $512\times512$.
(a) $128$ queries with an increasing number of target timesteps; (b) $64$-frame tracking with an increasing number of reconstructed points.
OpenD4RT uses $256\times256$ inputs, matching the original D4RT.}%
\label{fig:efficiency}
\vspace{-5pt}
\end{figure}

\input{tables/tracking}

Recall that our goal is to develop a unified model that efficiently supports diverse reconstruction tasks. To assess this, we evaluate the inference speed under varying output demands. \cref{fig:efficiency} shows how inference time scales with the requested output on $64$ images at $512\times512$ resolution. All methods are tested on a GH200 GPU. We report the average inference time over five runs, including both encoding and decoding. Since the code for D4RT~\citep{zhang26efficiently} is not available, we evaluate OpenD4RT~\citep{opend4rt2026}, following the original setup with $256\times256$ input images.
To ensure a fair comparison, we employ a chunk size of $256$ for OpenD4RT, ARROW~\cite{fradlin26arrow}, and \method, decoding $256$ queries in parallel.

With $128$ queries, the inference time of \method stays nearly constant as the number of target timesteps increases (\cref{fig:efficiency_timesteps}), whereas V-DPM~\citep{sucar26v-dpm} requires $188$ s for $64$ timesteps. As the number of tracked points across $64$ frames grows (\cref{fig:efficiency_queries}), \method takes only $4.3$ s for $230$K points, compared with $33$ s for OpenD4RT and $176$ s for ARROW. Notably, OpenD4RT operates at a lower resolution of $256\times256$, compared with $512\times512$ for \method, which accounts for its faster inference at small query counts.
These observations highlight the efficiency limitations of full-frame prediction for long-term sparse tracking and of pointwise querying for dense reconstruction. In contrast, \method scales efficiently with both temporal sequence length and spatial query density.

\subsection{Dynamic Modeling}%
\label{sec:exp_tracking}

We evaluate dynamic modeling through 3D point tracking on WorldTrack~\citep{feng25st4rtrack} and TAPVid-3D~\citep{koppula24tapvid-3d}.

\paragraph{WorldTrack.}
We follow the standard protocol~\citep{feng25st4rtrack}, widely used in previous work~\citep{luo264rc,lin26sm4rt,chen2026uniquery4r,fradlin26arrow}, and evaluate on Aria Digital Twin~\citep{pan23aria}, Dynamic Replica~\citep{karaev23dynamicstereo}, PointOdyssey~\citep{zheng23pointodyssey}, and Panoptic Studio~\citep{joo15panoptic}.
Each method receives $64$ RGB frames of a clip and reconstructs the 3D point trajectories in the coordinate system of the first camera.
The prediction for each clip is aligned with the ground truth using a single global median scale.
In \cref{tab:tracking}, we report the average percentage of points within $\{0.1,0.3,0.5,1.0\}$\,m of the ground truth (APD) and the mean 3D end-point error (EPE). We group the methods into task-specific 3D trackers (upper block) and unified reconstruction models (lower block), showing the former for reference, and focusing comparisons on the latter.
Note that some approaches employ the pretrained DA3~\citep{lin25depth}, whose training data include ADT, whereas ADT was excluded from the pretraining of our \omegaModel{} encoder, as confirmed by its authors.
For a fair comparison, we mark their ADT results in gray and exclude them from the ranking. Please refer to the supplementary material for more discussion.
\method achieves the best results in $13$ cases on WorldTrack, ranking second in the remaining three.
On Panoptic Studio, which contains real-world imagery and exclusively dynamic tracks, \method outperforms the concurrent method ARROW~\citep{fradlin26arrow} by $2.03$ in APD and reduces EPE from $0.1332$ to $0.1170$.

\input{tables/tapvid3d}
\input{tables/pose_reconstruction}

\paragraph{TAPVid-3D.}
Unlike WorldTrack, which defines all queries and evaluates tracks in the first frame, TAPVid-3D~\citep{koppula24tapvid-3d} allows queries from arbitrary frames and evaluates trajectories in the local camera frame.
Therefore, methods should account for camera motion in addition to tracking 3D points.
Following D4RT~\citep{zhang26efficiently}, we use the \emph{minival} split, comprising $50$ clips each from DriveTrack (DT)~\citep{balasingam24drivetrack}, Aria Digital Twin (ADT), and Panoptic Studio (PS).
For each clip, we evaluate the first $48$ frames using the provided point queries, without GT camera intrinsics.
For camera-coordinate evaluation, predicted points are transformed into each target camera frame using the estimated camera poses.
For world-coordinate evaluation, all trajectories are expressed in the first camera frame.
In both settings, predictions are aligned with GT using a median scale factor per clip.
We report APD computed with depth-adaptive thresholds~\citep{koppula24tapvid-3d} and the median-normalized $L_1$ error in \cref{tab:tapvid3d}.
\method surpasses D4RT on both ADT and PS, improving camera-coordinate tracking APD by 3.5 and 1.8, respectively. Notably, D4RT is trained on large-scale internal data in addition to Waymo, which may include diverse scenarios similar to those in DriveTrack. In contrast, \method is trained exclusively on public datasets with comparatively limited coverage of such scenes.

% \paragraph{Visibility for AJ and OA.}
% The visibility logit of \method is not trained (\cref{sec:training}), so for AJ and OA we combine a frozen 2D tracker with our geometry.
% CoTracker3~\citep{karaev25cotracker3} tracks the supplied queries in the original video and outputs a visibility probability $p$.
% Outside the band $0.5\le p\le 0.95$, we keep its decision (visible if $p>0.9$).
% Inside the band, we project our predicted target-frame point into the image with the predicted intrinsics and compare its depth $\widehat{Z}$ with the dense depth $\widehat{D}$ decoded from patch queries at that pixel.
% The point is deemed visible if $\widehat{Z}/\widehat{D}-1\le 0.03$, \ie, if it lies at most $3\%$ behind the predicted surface.
% If the projection is invalid, CoTracker3's decision is kept.
% CoTracker3 never changes the predicted 3D positions; it affects APD only through the points used for the scale fit.
% The band and tolerance were chosen on minival; tolerances of $3\%$, $3.5\%$, and $5\%$ change AJ, averaged over the three datasets, by less than $0.002$.
% All other methods use their own visibility predictions.

\begin{figure*}[t]
\centering
\includegraphics[width=\linewidth]{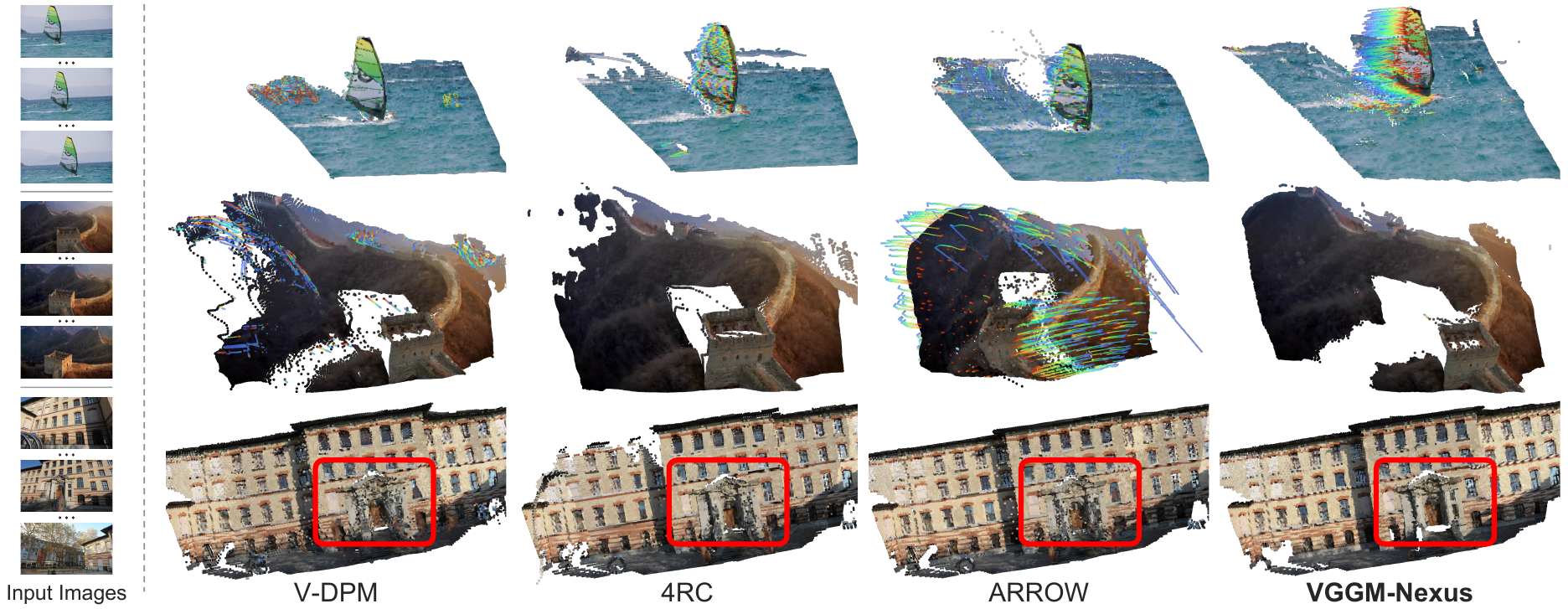}
\caption{\textbf{Qualitative results.}
The top row shows an outdoor scene with dynamic objects, while the bottom two rows depict static scenarios. Existing methods sometimes underestimate object motion, predict spurious motion in static regions, or produce noisy 3D reconstructions.
In contrast, \method accurately distinguishes dynamic and static regions, while recovering high-quality 3D geometry.}%
\label{fig:viz}
\vspace{-5pt}
\end{figure*}

\subsection{Static Reconstruction}%
\label{sec:exp_geometry}

Beyond modeling dynamics, our goal is to develop a unified model that supports diverse geometric reconstruction tasks.
We therefore extend our evaluation to static structure recovery, including camera pose estimation, multi-view 3D reconstruction, and depth estimation.

\paragraph{Camera pose and multi-view reconstruction.}
We assess camera pose estimation on Sintel~\citep{butler12a-naturalistic}, 7-Scenes~\citep{shotton13scene}, and ScanNet~\citep{dai17scannet}, alongside multi-view reconstruction on 7-Scenes and Neural RGB-D~\citep{azinovic22neural}.
For camera pose estimation, we report AUC@3 and AUC@30~\citep{wang25vggt,wang26vggt-omega} computed from relative rotation and translation errors across all image pairs.
For multi-view reconstruction, we measure Chamfer distance (CD), pointwise $L_1$ error (L1), and normal consistency (NC).
Following the setup in~\citep{luo264rc,lan26stream3r,wang25continuous}, we align the predicted pointmaps with GT using a median-depth shift and scale normalization, followed by ICP\@.
The results are shown in \cref{tab:pointmap}.
We focus on comparisons with unified 3D/4D models, while reporting expert 3D reconstruction methods for reference.
Among these models, \method achieves the highest AUC@3 on all three datasets, showing superior camera pose accuracy under strict error thresholds.
For multi-view 3D reconstruction, \method ranks first on five of the six metrics, demonstrating accurate and consistent static reconstruction across different scenes.

\input{tables/depth}

\paragraph{Depth estimation.}
Furthermore, we evaluate depth estimation on Bonn~\citep{palazzolo2019refusion}, ETH3D~\citep{schops17a-multi-view}, and KITTI~\citep{geiger13vision} with up to $10$ frames per clip.
Following~\citep{wang26vggt-omega}, we perform per-frame median scale-and-shift alignment between predicted depths and GT\@.
Depth estimation directly evaluates per-frame geometry in local camera coordinates, providing a complementary assessment of geometric accuracy without the influence of inter-frame camera pose errors.
We report AbsRel and $\delta_{<1.25}$ in \cref{tab:depth}, where \method yields the best results across all six metrics among unified models.

Recall that we train the SDP head from scratch and share it across static and dynamic reconstruction.
Despite this unified design, \method outperforms \omegaModel{} on several metrics, such as CD, L1, and NC on 7-Scenes, as well as AbsRel and $\delta_{<1.25}$ on Bonn.
We further illustrate its effectiveness with qualitative results in \cref{fig:viz}.
Existing unified methods sometimes fail to capture object motion, introduce artificial motion in static areas, or yield noisy 3D geometry.
In comparison, \method captures temporal evolution, preserves the stability of stationary structures, and recovers cleaner geometry.
These findings highlight the promise of the proposed SDP head as a general-purpose module for unified visual geometry-grounded reconstruction.

\subsection{Ablation Studies}%
\label{sec:exp_ablation}

% \input{tables/backbone_depth}

% \paragraph{Effect of the backbone.}
% \method and ARROW build on different geometry models, \omegaModel{} and DA3~\citep{lin25depth}, respectively.
% DA3 lists ADT among its training data~\citep{lin25depth}, so ADT is not a held-out benchmark for ARROW or for the other methods initialized from DA3 (Track4World, Point4D, 4RC, OmniX, SM4RT, and UniQuery4R).
% We therefore show their ADT results in grey and exclude them from the ranking in \cref{tab:tracking,tab:tapvid3d}.
% Because both methods derive every tracked point from per-frame geometry, backbone depth errors propagate directly into the trajectories.
% \Cref{tab:backbone} compares the depth accuracy of the two backbones on the WorldTrack datasets.
% ADT shows the largest difference, with \omegaModel{} at about twice the AbsRel of DA3 ($0.097$ \vs $0.046$).
% The gap is smaller on PointOdyssey, and \omegaModel{} is more accurate on Panoptic Studio and Dynamic Replica.
% On these three datasets, \method matches or exceeds ARROW in overall APD and EPE, which suggests that its lower ADT accuracy stems mainly from the depth of the backbone on this domain rather than from the query decoder.

\input{tables/ablation}

\cref{tab:ablation_design} investigates the key design choices of \method.
Variant A replaces the hierarchical expansion with $1\times1 \rightarrow 1\times1 \rightarrow 7\times7$ regression; Variant B keeps this regression and enables the local source-feature fusion in \cref{eq:fusion}; Variant C changes the steered-ray lifting in \cref{eq:point} to direct xyz regression. We retain the same target-attention configuration across all variants, as it provides essential temporal information for modeling dynamics. Here, all variants and the full model are trained for $80{,}000$ updates with identical data and optimization settings.

We report average WorldTrack APD for 3D point tracking, CD for multi-view reconstruction, and AbsRel for depth estimation. It is worth noting that direct xyz regression predicts camera-axis depth through its $z$-coordinate, similar to our steered-ray lifting. Variant C thus yields depth AbsRel close to the full model. Apart from this, source-frame fusion and hierarchical expansion improve WorldTrack APD by $2.96$ and $1.04$, respectively. Steered-ray lifting further improves APD by $0.26$ and also reduces CD by $0.0017$. These results highlight the contribution of location-specific source features, the importance of hierarchical upsampling, and the benefits of incorporating camera geometry. 

%% file: tables/tracking.tex
% Adapted from ARROW Table 1, arXiv:2610.01314 (2026-10-01).
% ARROW baseline entries reproduce its published WorldTrack scores.
% Track4D: Track4D paper tables/track_results.tex, RTV readout; APD converted to percent.
% PStudio contains dynamic tracks; the RTV APD/EPE are 0.8101/0.1596.
% Track4D scores use 49 frames / Sim(3); ARROW rows use 64 frames / median scale.
% Add verified results for \method; DO NOT use the 16-frame 25-clip training monitor.
% Cell shading is computed per column over the unified methods below the second \midrule; expert rows above it are unshaded. ADT cells of DA3-initialized
% methods (Track4World, Point4D, 4RC, OmniX, SM4RT, UniQuery4R, ARROW) are greyed
% (\notfair) and excluded: DA3 Tab. 1 lists AriaDigitalTwin (237 scenes) in training.
% Evidence: project doc claude/ADT_TRAINING_EXPOSURE.md.
% Requires graphicx and booktabs in the main preamble.

\begin{table*}[t]
\centering
\caption{\textbf{WorldTrack 3D point tracking.}
We follow the standard WorldTrack protocol, evaluating methods on the first $64$ frames of each sequence, predicting 3D tracks for first-frame queries in the first camera frame, and aligning predictions with GT using a median scale factor per clip.
Methods are grouped into task-specific 3D trackers (upper block) and general-purpose reconstruction models (lower block).
The upper block is reported for reference, while \rankkey{rankonebg}{best} and \rankkey{ranktwobg}{second-best} results are highlighted only within the lower block.
We mark ADT results of some methods in \notfair{gray} and exclude them from ranking, since they use pretrained DA3~\citep{lin25depth}, whose training data include ADT\@.}%
\label{tab:tracking}
{\setlength{\tabcolsep}{2.75pt}%
\renewcommand{\arraystretch}{1.12}%
\resizebox{\textwidth}{!}{%
\begin{tabular}{@{}l*{16}{c}@{}}
\toprule
& \multicolumn{4}{c}{Aria Digital Twin} & \multicolumn{4}{c}{Dynamic Replica} & \multicolumn{4}{c}{PointOdyssey} & \multicolumn{4}{c}{Panoptic Studio} \\
\cmidrule(lr){2-5} \cmidrule(lr){6-9} \cmidrule(lr){10-13} \cmidrule(l){14-17}
Method & \multicolumn{2}{c}{APD $\uparrow$} & \multicolumn{2}{c}{EPE $\downarrow$} & \multicolumn{2}{c}{APD $\uparrow$} & \multicolumn{2}{c}{EPE $\downarrow$} & \multicolumn{2}{c}{APD $\uparrow$} & \multicolumn{2}{c}{EPE $\downarrow$} & \multicolumn{2}{c}{APD $\uparrow$} & \multicolumn{2}{c}{EPE $\downarrow$} \\
\cmidrule(lr){2-3} \cmidrule(lr){4-5} \cmidrule(lr){6-7} \cmidrule(lr){8-9} \cmidrule(lr){10-11} \cmidrule(lr){12-13} \cmidrule(lr){14-15} \cmidrule(l){16-17}
& All & Dyn. & All & Dyn. & All & Dyn. & All & Dyn. & All & Dyn. & All & Dyn. & All & Dyn. & All & Dyn. \\
\midrule
SpatialTrackerV2~\citep{xiao25spatialtrackerv2} & 91.75 & 83.18 & 0.0964 & 0.1631 & 69.90 & 67.18 & 0.2986 & 0.3348 & 67.36 & 68.03 & 0.4299 & 0.4789 & 73.42 & 73.42 & 0.2397 & 0.2397 \\
St4RTrack~\citep{feng25st4rtrack} & 72.89 & 77.98 & 0.2958 & 0.2131 & 74.29 & 76.85 & 0.2600 & 0.1973 & 67.45 & 69.89 & 0.3144 & 0.2722 & 70.79 & 70.79 & 0.2480 & 0.2480 \\
% Trace Anything~\citep{liu26trace} & 75.71 & 76.07 & 0.2517 & 0.3675 & 60.64 & 60.58 & 0.5751 & 0.4730 & 39.51 & 43.70 & 1.0546 & 0.8906 & 71.17 & 71.17 & 0.2788 & 0.2788 \\
% Track4World~\citep{lu2026track4world} & \notfair{79.84} & \notfair{88.48} & \notfair{0.2173} & \notfair{0.1119} & 71.49 & 70.24 & 0.2709 & 0.2740 & 66.78 & 68.19 & 0.3505 & 0.3151 & 73.16 & 73.16 & 0.2265 & 0.2265 \\
Point4D~\citep{jeon2026point4d} & \notfair{62.73} & \notfair{77.38} & \notfair{0.4462} & \notfair{0.3093} & 77.77 & 70.72 & 0.2356 & 0.3004 & 69.84 & 72.55 & 0.3604 & 0.3580 & 72.92 & 72.92 & 0.2354 & 0.2354 \\
Track4D~\citep{lan26track4d} & 84.69 & 84.55 & 0.1652 & 0.1486 & 72.24 & 76.44 & 0.2819 & 0.2193 & 75.88 & 75.06 & 0.2437 & 0.2567 & 70.14 & 70.14 & 0.2845 & 0.2845 \\
TrackEverything\textsuperscript{$\dagger$}~\citep{jain2026trackeverything} & 92.43 & 87.26 & 0.0988 & 0.2489 & 76.44 & 70.61 & 0.2503 & 0.3395 & 73.77 & 72.65 & 0.4161 & 0.4397 & 70.78 & 70.78 & 0.2431 & 0.2431 \\
\midrule
V-DPM~\citep{sucar26v-dpm} & \ranktwo{85.35} & \ranktwo{73.27} & \ranktwo{0.1763} & 0.2852 & 77.28 & 80.13 & 0.2306 & 0.1904 & 80.47 & 82.59 & 0.1886 & 0.1672 & 77.11 & 77.11 & 0.1881 & 0.1881 \\
Any4D~\citep{karhade2026any4d} & 57.88 & 69.59 & 0.4149 & \ranktwo{0.2783} & 79.45 & 69.74 & 0.2140 & 0.2976 & 66.87 & 67.86 & 0.3498 & 0.3574 & 63.98 & 63.98 & 0.2978 & 0.2978 \\
OpenD4RT\textsuperscript{*}~\citep{opend4rt2026} & 71.92 & 72.68 & 0.2814 & 0.3189 & 76.59 & 82.18 & 0.2438 & 0.1754 & 67.61 & 70.09 & 0.3220 & 0.2969 & 78.98 & 78.98 & 0.1794 & 0.1794 \\
4RC~\citep{luo264rc} & \notfair{83.19} & \notfair{71.83} & \notfair{0.1864} & \notfair{0.2797} & 84.41 & 76.27 & 0.1750 & 0.2515 & 83.15 & 83.83 & 0.2175 & 0.2351 & 68.19 & 68.19 & 0.2657 & 0.2657 \\
OmniX~\citep{jiang26omnix} & \notfair{91.05} & \notfair{86.58} & \notfair{0.1029} & \notfair{0.2172} & 79.91 & 72.64 & 0.2138 & 0.3071 & 78.68 & 78.47 & 0.2545 & 0.2779 & 77.23 & 77.23 & 0.1994 & 0.1994 \\
SM4RT~\citep{lin26sm4rt} & \notfair{86.86} & \notfair{80.55} & \notfair{0.1515} & \notfair{0.1876} & 82.77 & 73.70 & 0.1848 & 0.2654 & 81.05 & 80.69 & 0.2345 & 0.2614 & 78.76 & 78.76 & 0.1788 & 0.1788 \\
UniQuery4R~\citep{chen2026uniquery4r} & \notfair{87.18} & \notfair{90.11} & \notfair{0.1387} & \notfair{0.0982} & 79.25 & 81.95 & 0.2146 & 0.1633 & 83.84 & 85.47 & 0.1607 & 0.1510 & 84.76 & 84.76 & 0.1339 & 0.1339 \\
ARROW\textsuperscript{$\dagger$}~\citep{fradlin26arrow} & \notfair{93.55} & \notfair{90.63} & \notfair{0.0818} & \notfair{0.0943} & \ranktwo{88.00} & \rankone{91.47} & \ranktwo{0.1426} & \rankone{0.0896} & \ranktwo{85.26} & \rankone{86.72} & \ranktwo{0.1532} & \ranktwo{0.1417} & \ranktwo{85.76} & \ranktwo{85.76} & \ranktwo{0.1332} & \ranktwo{0.1332} \\
\textbf{\method{}} & \rankone{90.76} & \rankone{88.57} & \rankone{0.1032} & \rankone{0.1108} & \rankone{88.67} & \ranktwo{87.94} & \rankone{0.1347} & \ranktwo{0.1208} & \rankone{85.59} & \ranktwo{85.70} & \rankone{0.1439} & \rankone{0.1291} & \rankone{87.79} & \rankone{87.79} & \rankone{0.1170} & \rankone{0.1170} \\
\bottomrule
\end{tabular}%
}%
}
\vspace{1mm}
{\footnotesize\raggedright \textsuperscript{*}OpenD4RT~\citep{opend4rt2026} is an unofficial implementation of D4RT~\citep{zhang26efficiently}.
\textsuperscript{$\dagger$}Concurrent works.\par}
\vspace{-5pt}
\end{table*}

%% file: tables/tapvid3d.tex
\begin{table}[t]
\centering
\caption{\textbf{TAPVid-3D 3D point tracking.}
We follow the setup~\citep{koppula24tapvid-3d} adopted by D4RT~\citep{zhang26efficiently}, evaluating on the first $48$ frames of $50$ clips per dataset without GT intrinsics.
Both camera-coordinate and world-coordinate tracking are included.
We compare \method against D4RT and highlight the better of the two in bold.}%
\label{tab:tapvid3d}
\begingroup
\footnotesize
\setlength{\tabcolsep}{1.6pt}
\renewcommand{\arraystretch}{1.12}
\begin{adjustbox}{max width=\linewidth}
\begin{tabular}{@{}l*{7}{c}@{}}
\toprule
& \multicolumn{3}{c}{Camera coord.} & \multicolumn{4}{c}{World coord.} \\
\cmidrule(lr){2-4}\cmidrule(l){5-8}
Method & DT & ADT & PS & \multicolumn{2}{c}{DT} & \multicolumn{2}{c}{ADT} \\
\cmidrule(lr){2-2}\cmidrule(lr){3-3}\cmidrule(lr){4-4}\cmidrule(lr){5-6}\cmidrule(l){7-8}
 & APD$\uparrow$ & APD$\uparrow$ & APD$\uparrow$ & APD$\uparrow$ & $L_1\!\downarrow$ & APD$\uparrow$ & $L_1\!\downarrow$ \\
\midrule
% CoTracker3~\citep{karaev25cotracker3} + VGGT~\citep{wang25vggt} & 14.4 & 13.4 & 5.7 & 14.1 & 0.042 & 14.7 & 0.161 \\
CoTracker3~\citep{karaev25cotracker3} + $\Omega$~\citep{wang26vggt-omega} & 16.3 & 40.3 & 6.8 & 18.5 & 0.043 & 38.1 & 0.078 \\
SpatialTrackerV2~\citep{xiao25spatialtrackerv2} & 8.3 & 34.5 & 10.4 & 5.3 & 0.042 & 30.5 & 0.074 \\
TrackEverything\textsuperscript{$\dagger$}~\citep{jain2026trackeverything} & 16.5 & 41.6 & 7.2 & 12.8 & 0.044 & 36.5 & 0.083 \\
\midrule
D4RT~\citep{zhang26efficiently} & \textbf{34.5} & 31.9 & 18.6 & \textbf{37.3} & \textbf{0.020} & 31.9 & 0.096 \\
\textbf{\method{}} & 18.1 & \textbf{35.4} & \textbf{20.4} & 14.1 & 0.040 & \textbf{33.1} & \textbf{0.076} \\
\bottomrule
\end{tabular}
\end{adjustbox}
\endgroup
\vspace{-10pt}
\end{table}

%% file: tables/pose_reconstruction.tex
% Source: results tables supplied by the author on 5 Nov 2026 (pasted Markdown and screenshot; 4-decimal values); ScanNet camera-pose results supplied later the same day (pasted table).
% VGGM-Nexus row: first_round_finetune/checkpoint-4-ema.
% Merged camera-pose and point-map table. ATE, RPE and Neural RGB-D, TUM and ETH3D pose results and Sintel and ETH3D point-map results and the OpenD4RT row are intentionally omitted.
% Values rounded half-up from the 4-decimal summary; shading = top-2 distinct displayed values per column among the methods below the second midrule.
\begin{table*}[t]
\centering
\caption{\textbf{Camera pose estimation and multi-view 3D reconstruction.}
For camera pose, we measure AUC@3 and AUC@30 (\%).
For 3D reconstruction, we report Chamfer distance (CD), pointwise $L_1$ error (L1), and normal consistency (NC).
Methods in the upper block are expert 3D reconstruction models, included for reference.
Shading marks the \rankkey{rankonebg}{best} and \rankkey{ranktwobg}{second-best} general-purpose models in each column.}%
\label{tab:pointmap}
\begingroup
\centering
\footnotesize
\setlength{\tabcolsep}{0.55pt}
\renewcommand{\arraystretch}{1.19}
\begin{adjustbox}{max width=\linewidth}
\begin{tabular}{@{}l*{6}{>{\centering\arraybackslash}p{36.2pt}}*{6}{>{\centering\arraybackslash}p{36.2pt}}@{}}
\toprule[1.2pt]
& \multicolumn{6}{c}{\textbf{Camera Pose}} & \multicolumn{6}{c}{\textbf{Multi-View 3D Reconstruction}} \\
\cmidrule(lr){2-7} \cmidrule(lr){8-13}
Method & \multicolumn{2}{c}{Sintel} & \multicolumn{2}{c}{7-Scenes} & \multicolumn{2}{c}{ScanNet} & \multicolumn{3}{c}{7-Scenes} & \multicolumn{3}{c}{Neural RGB-D} \\
\cmidrule(lr){2-3} \cmidrule(lr){4-5} \cmidrule(lr){6-7} \cmidrule(lr){8-10} \cmidrule(lr){11-13}
& AUC@3$\uparrow$ & AUC@30$\uparrow$ & AUC@3$\uparrow$ & AUC@30$\uparrow$ & AUC@3$\uparrow$ & AUC@30$\uparrow$ & CD$\downarrow$ & L1$\downarrow$ & NC$\uparrow$ & CD$\downarrow$ & L1$\downarrow$ & NC$\uparrow$ \\
\midrule[0.7pt]
% STream3R~\citep{lan26stream3r} & 5.54 & 46.38 & 8.64 & 65.74 & 8.47 & 68.66 & 0.0406 & 0.0685 & 0.7277 & 0.0352 & 0.0434 & 0.8774 \\
VGGT~\citep{wang25vggt} & 16.01 & 59.85 & 14.41 & 71.64 & 14.81 & 75.99 & 0.0371 & 0.0605 & 0.7456 & 0.0177 & 0.0204 & 0.9437 \\
% $\pi^{3}$~\citep{wang26pi3} & 19.96 & 53.32 & 13.32 & 73.94 & 17.66 & 78.42 & 0.0192 & 0.0358 & 0.8034 & 0.0148 & 0.0181 & 0.9430 \\
DA3~\citep{lin25depth} & 17.13 & 55.16 & 13.96 & 72.81 & 14.70 & 76.52 & 0.0390 & 0.0600 & 0.7540 & 0.0151 & 0.0194 & 0.9414 \\
VGGT-$\Omega$~\citep{wang26vggt-omega} & 35.78 & 64.39 & 15.05 & 76.71 & 15.24 & 76.36 & 0.0259 & 0.0489 & 0.7473 & 0.0099 & 0.0129 & 0.9437 \\
\midrule[0.55pt]
V-DPM~\citep{sucar26v-dpm} & 17.05 & 58.22 & 16.56 & 72.50 & \ranktwo{14.54} & \ranktwo{76.59} & 0.0281 & 0.0486 & \rankone{0.7889} & 0.0251 & 0.0298 & 0.9215 \\
Any4D~\citep{karhade2026any4d} & 1.57 & 44.02 & 5.56 & 58.11 & 4.93 & 57.62 & 0.0353 & 0.0561 & 0.7267 & 0.0377 & 0.0439 & 0.8621 \\
4RC~\citep{luo264rc} & 13.49 & 50.43 & 15.96 & 72.76 & 14.40 & \rankone{76.67} & 0.0334 & 0.0521 & 0.7769 & 0.0172 & 0.0203 & \ranktwo{0.9424} \\
OmniX~\citep{jiang26omnix} & 23.14 & \ranktwo{63.49} & 16.67 & 74.16 & 13.68 & 73.54 & \ranktwo{0.0230} & 0.0421 & 0.7878 & \ranktwo{0.0146} & \ranktwo{0.0177} & 0.9400 \\
SM4RT~\citep{lin26sm4rt} & 14.41 & 41.81 & 15.36 & 72.38 & 12.65 & 74.99 & 0.0387 & 0.0652 & 0.7105 & 0.0276 & 0.0441 & 0.8274 \\
UniQuery4R~\citep{chen2026uniquery4r} & 20.16 & 61.50 & \ranktwo{17.39} & \ranktwo{75.04} & 13.93 & 76.08 & 0.0510 & 0.0873 & 0.6510 & 0.0724 & 0.1076 & 0.6914 \\
ARROW\textsuperscript{$\dagger$}~\citep{fradlin26arrow} & \ranktwo{28.78} & 59.72 & 14.90 & 73.59 & 10.75 & 73.34 & 0.0239 & \ranktwo{0.0394} & \ranktwo{0.7882} & 0.0210 & 0.0236 & 0.9368 \\
\textbf{VGGM-Nexus} & \rankone{29.74} & \rankone{68.52} & \rankone{18.03} & \rankone{76.14} & \rankone{14.61} & 75.60 & \rankone{0.0209} & \rankone{0.0383} & 0.7791 & \rankone{0.0123} & \rankone{0.0142} & \rankone{0.9444} \\
\bottomrule[1.2pt]
\end{tabular}
\end{adjustbox}
\endgroup
\vspace{-5pt}
\end{table*}

%% file: tables/depth.tex
% Source: results table supplied by the author on 6 Nov 2026 (screenshot; 4-decimal values); replaces the 5 Nov results.
% VGGM-Nexus row: checkpoint not stated with the 6 Nov results.
% Sintel video-depth results and the OpenD4RT row are intentionally omitted.
% Values rounded half-up from the 4-decimal summary; shading = top-2 distinct displayed values per column among the methods below the second midrule.
\begin{table}[t]
\centering
\caption{\textbf{Depth estimation.} AbsRel and $\delta_{<1.25}$ (\%) are reported.
The \rankkey{rankonebg}{best} and \rankkey{ranktwobg}{second-best} unified models are marked.}%
\label{tab:depth}
\begingroup
\centering
\footnotesize
\setlength{\tabcolsep}{2.0pt}
\renewcommand{\arraystretch}{1.19}
\begin{adjustbox}{max width=\linewidth}
\begin{tabular}{@{}lcccccc@{}}
\toprule[1.2pt]
\multirow{2}{*}{Method} & \multicolumn{2}{c}{Bonn} & \multicolumn{2}{c}{ETH3D} & \multicolumn{2}{c}{KITTI} \\
\cmidrule(lr){2-3} \cmidrule(lr){4-5} \cmidrule(lr){6-7}
 & AbsRel$\downarrow$ & $\delta_{<1.25}\uparrow$ & AbsRel$\downarrow$ & $\delta_{<1.25}\uparrow$ & AbsRel$\downarrow$ & $\delta_{<1.25}\uparrow$ \\
\midrule[0.7pt]
% STream3R~\citep{lan26stream3r} & 0.0341 & 98.50 & 0.0245 & 99.37 & 0.0477 & 97.47 \\
VGGT~\citep{wang25vggt} & 0.0528 & 94.57 & 0.0480 & 96.95 & 0.0537 & 96.38 \\
% $\pi^{3}$~\citep{wang26pi3} & 0.0295 & 99.03 & 0.0278 & 99.17 & 0.0327 & 99.04 \\
DA3~\citep{lin25depth} & 0.0380 & 98.19 & 0.0305 & 97.95 & 0.0452 & 98.33 \\
VGGT-$\Omega$~\citep{wang26vggt-omega} & 0.0328 & 98.39 & 0.0155 & 99.83 & 0.0349 & 98.94 \\
\midrule[0.55pt]
V-DPM~\citep{sucar26v-dpm} & 0.0374 & \ranktwo{98.86} & 0.0604 & 95.02 & 0.0349 & \ranktwo{98.89} \\
Any4D~\citep{karhade2026any4d} & 0.0391 & 98.62 & 0.0710 & 95.13 & 0.0523 & 98.04 \\
4RC~\citep{luo264rc} & 0.0370 & 98.64 & \ranktwo{0.0223} & \ranktwo{98.63} & \ranktwo{0.0335} & 98.79 \\
OmniX~\citep{jiang26omnix} & 0.0382 & 98.38 & 0.0301 & 98.09 & 0.0354 & 98.76 \\
SM4RT~\citep{lin26sm4rt} & 0.0371 & 98.64 & 0.0225 & \ranktwo{98.63} & 0.0336 & 98.80 \\
UniQuery4R~\citep{chen2026uniquery4r} & 0.0384 & 98.78 & 0.0433 & 98.13 & 0.0990 & 92.70 \\
ARROW\textsuperscript{$\dagger$}~\citep{fradlin26arrow} & \ranktwo{0.0352} & 98.53 & 0.0340 & 94.33 & 0.0410 & 98.29 \\
\textbf{VGGM-Nexus} & \rankone{0.0294} & \rankone{99.11} & \rankone{0.0174} & \rankone{99.72} & \rankone{0.0334} & \rankone{98.90} \\
\bottomrule[1.2pt]
\end{tabular}
\end{adjustbox}
\endgroup
\vspace{-5pt}
\end{table}

%% file: tables/ablation.tex
\begin{table}[t]
\centering\small
\caption{\textbf{SDP design ablation.}
\emph{Param.} denotes the parameterization, comparing xyz regression with our steered-ray lifting; \emph{Src.} indicates source-frame fusion; \emph{Prog.} is the progressive expansion. We report average WorldTrack APD for 3D tracking, CD for 3D reconstruction, and AbsRel for depth estimation.}
\label{tab:ablation_design}
% \setlength{\tabcolsep}{4pt}
% \begin{adjustbox}{max width=\columnwidth}
% \begin{tabular}{@{}lccccccc@{}}
% \toprule
% \multirow{2}{*}{Variant} & \multirow{2}{*}{Param.} & \multirow{2}{*}{Src.} & \multirow{2}{*}{Prog.} & \multicolumn{2}{c}{APD $\uparrow$} & \multicolumn{2}{c}{EPE $\downarrow$} \\
% \cmidrule(lr){5-6}\cmidrule(l){7-8} & & & & All & Dyn. & All & Dyn. \\
% \midrule
% A & $z{+}\boldsymbol\delta$ & --- & --- & \blank & \blank & \blank & \blank \\
% B & $z{+}\boldsymbol\delta$ & --- & \checkmark & 77.85 & 77.23 & 0.2189 & 0.2008 \\
% C & xyz & \checkmark & \checkmark & 82.87 & 81.00 & 0.1642 & 0.1653 \\
% \rowcolor{nexusgray}
% \textbf{full model} & $z{+}\boldsymbol\delta$ & \checkmark & \checkmark & \textbf{83.13} & \textbf{81.48} & \textbf{0.1607} & \textbf{0.1639} \\
% \bottomrule
% \end{tabular}
% \end{adjustbox}
\begingroup
\small
\setlength{\tabcolsep}{5pt}
\begin{adjustbox}{max width=\columnwidth}
\begin{tabular}{lcccccc}
\toprule
& \multicolumn{3}{c}{Variant} & Tracking & Pointmap & Depth \\
\cmidrule(lr){2-4}
& Param. & Src. & Prog. & APD$\uparrow$ & CD$\downarrow$ & AbsRel$\downarrow$ \\
\midrule
A & $z{+}\boldsymbol\Delta$ & -- & -- & 78.97 & 0.0186 & 0.0328 \\
B & $z{+}\boldsymbol\Delta$ & \checkmark & -- & 81.93 & 0.0157  & 0.0248 \\
C & xyz  & \checkmark & \checkmark & 82.71 & 0.0172 & 0.0247 \\
\rowcolor{nexusgray} \textbf{full model} & $z{+}\boldsymbol\Delta$ & \checkmark & \checkmark & \textbf{82.97} & \textbf{0.0155} & \textbf{0.0245} \\
\bottomrule
\end{tabular}
\end{adjustbox}
\endgroup
\vspace{-5pt}
\end{table}

%% file: sections/conclusion.tex
\section{Conclusion}
We presented \method, a unified visual geometry-grounded model for efficient and accurate static 3D and dynamic 4D reconstruction.
We introduced a new \emph{point-to-patch querying} paradigm that shares computation across neighboring points while supporting flexible sparse and dense predictions.
We further developed a sparse-to-dense prediction head that integrates hierarchical upsampling with target-frame cross-attention and source-frame feature fusion, facilitating fine-grained geometric modeling at reduced computational cost.
Extensive experiments across 3D point tracking, multi-view reconstruction, camera pose estimation, and depth estimation demonstrated superior efficiency and accuracy over existing unified models, while remaining competitive with task-specific approaches.
For details on ethics, data protection, and copyright, please see \url{https://www.robots.ox.ac.uk/~vedaldi/research/union/ethics.html}.

%% file: sections/acknowledgments.tex
\paragraph{Acknowledgments.}
This research was supported by ERC-CoG 101001212-UNION, a Royal Society Faraday Discovery Fellowship FDF\textbackslash{}S2\textbackslash{}251003, and Isambard-AI National AI Research Resource 0261-1374-8393-1. We thank Jianyuan Wang and Nikita Araslanov for the valuable discussions.

%% file: sections/appendix_arxiv.tex
\providecommand{\method}{VGGM-Nexus\xspace}
\providecommand{\omegaModel}{VGGT-$\Omega$\xspace}
\providecommand{\blank}{\phantom{00.00}}
\providecommand{\todo}[1]{{\color{red}[TODO: #1]}}
\providecommand{\uv}{\mathbf{u}}
\providecommand{\notfair}[1]{\textcolor[gray]{0.75}{#1}}
\providecolor{nexusgray}{HTML}{F0F4F7}

% arXiv version of appendix.tex: it is \input in arxiv.tex after the references of the paper.
% It differs from appendix.tex in three places: the references to the main paper below are links,
% the page numbers are not restarted, and the Video Demos section points to the project page.
% References to the main paper.
\providecommand{\mainSecSDP}{\cref{sec:sdp}\xspace}
% The setup subsection has no label in experiments.tex, so its number is written out (the link uses hyperref's own anchor).
\providecommand{\mainSecSetup}{Sec.~\hyperlink{subsection.4.1}{4.1}\xspace}
\providecommand{\mainSecDynamic}{\cref{sec:exp_tracking}\xspace}
\providecommand{\mainSecAblation}{\cref{sec:exp_ablation}\xspace}
\providecommand{\mainFigTime}{\cref{fig:efficiency}\xspace}
\providecommand{\mainFigQual}{\cref{fig:viz}\xspace}
\providecommand{\mainTabTrack}{\cref{tab:tracking}\xspace}
\providecommand{\mainTabTap}{\cref{tab:tapvid3d}\xspace}
\providecommand{\mainTabAblation}{\cref{tab:ablation_design}\xspace}
\providecommand{\mainEqPyramid}{\cref{eq:pyramid}\xspace}
\providecommand{\mainEqAdaLN}{\cref{eq:condition}\xspace}
\providecommand{\mainEqAttn}{\cref{eq:attention}\xspace}
\providecommand{\mainEqFusion}{\cref{eq:fusion}\xspace}
\providecommand{\mainEqLift}{\cref{eq:point}\xspace}
\providecommand{\mainEqLoss}{\cref{eq:pointloss}\xspace}

\clearpage
\maketitlesupplementary
\appendix

% Tables and figures of the supplementary material are numbered S1, S2, ...
\setcounter{table}{0}
\setcounter{figure}{0}
\renewcommand{\thetable}{S\arabic{table}}
\renewcommand{\thefigure}{S\arabic{figure}}
\makeatletter
\@ifundefined{theHtable}{}{\renewcommand{\theHtable}{S\arabic{table}}}
\@ifundefined{theHfigure}{}{\renewcommand{\theHfigure}{S\arabic{figure}}}
\makeatother

This supplementary material is organized as follows.
\cref{sec:supp_patch} explains the choice of the $15\times15$ patch and how overlapping predictions are handled.
% on the \omegaModel checkpoint and on AdaLN.
\cref{sec:supp_da3} compares the DA3 and \omegaModel encoders, discusses the exposure of DA3 to Aria Digital Twin, and studies \method with a DA3 encoder.
\cref{sec:supp_efficiency} gives further efficiency results, including FLOPs and memory. \cref{sec:supp_ablation} reports ablations on AdaLN.
\cref{sec:supp_data} details the dataset configuration and clarifies our use of Dynamic Replica and PointOdyssey, and \cref{sec:supp_limitations} discusses limitations. All ablations follow the protocol of \mainSecAblation: models are trained for $80{,}000$ updates with identical data and optimization settings. 
% -----------------------------------------------------------------------------------------------------
\section{Point-to-Patch Geometry}
\label{sec:supp_patch}

\paragraph{Feature pyramid.}
We first recall how the feature pyramid of \mainEqPyramid is obtained.
The encoder~\citep{wang26vggt-omega} reassembles the tokens of four transformer layers into feature maps and fuses them from coarse to fine in four stages.
We take the outputs of these stages as the pyramid levels $\mathbf{F}^i_4$, $\mathbf{F}^i_3$, $\mathbf{F}^i_2$, and $\mathbf{F}^i_1$, which have $1/16$, $1/8$, $1/4$, and $1/4$ of the image resolution, respectively. Note that the pyramid is computed once per frame and shared by all queries at inference.

\paragraph{Alignment with the feature pyramid.}
We choose the patch size and the upsampling so that, at every level, a query accounts for roughly the image area that one feature token of that level describes (\cref{tab:supp_hierarchy}).
In our encoder~\citep{wang26vggt-omega}, a token of the coarsest feature map $\mathbf{F}^s_4$ corresponds to a $16\times16$ area of the image.
A root query is sampled from this map, and we therefore let it predict a $15\times15$ patch.
In the next two feature maps, a token corresponds to $8\times8$ and $4\times4$ pixels, and we adjust the upsampling accordingly: the root grows into $3\times3$ queries that each account for a $7\times7$ area, and then into $7\times7$ queries that each account for a $3\times3$ area.
The finest map has the same resolution as the previous one, so the last level refines the $7\times7$ queries without upsampling. 

\paragraph{Why odd sizes.}
The query areas in \cref{tab:supp_hierarchy} are one pixel smaller than the corresponding tokens, $15$, $7$, and $3$ instead of $16$, $8$, and $4$, because odd sizes are critical in our method.
A root query is anchored at a source pixel $\uv$, and a sparse query returns the prediction for exactly this pixel.
The patch therefore needs a central pixel, which only an odd size provides.
In a $16\times16$ patch, the center falls between four pixels, so the queried pixel would lie off-center. The same argument applies at every level of the expansion. We implement the expansion with $3\times3$ transposed convolutions of stride~$2$, which map a grid of size $n$ to $2n+1$.
The grid hence grows as $1 \times 1 \rightarrow 3 \times 3\rightarrow 7 \times 7$, and the final $3\times3$ output extends it to $15$ pixels. Each size is the largest odd size that fits in the corresponding token.

\begin{table}[t]
\centering\small
\caption{\textbf{Alignment of the SDP head with the feature pyramid.} At every level, the image area that one query accounts for (\emph{query area}) roughly matches the area covered by one feature token (\emph{token area}), both in pixels. Query areas are odd-sized so that every query has a central pixel.}
\label{tab:supp_hierarchy}
\setlength{\tabcolsep}{9pt}
\begin{tabular}{@{}lccc@{}}
\toprule
Level & Token area & Query area & Query grid \\
\midrule
$k=4$ (root) & $16\times16$ & $15\times15$ & $1\times1$ \\
$k=3$ & $8\times8$ & $7\times7$ & $3\times3$ \\
$k=2$ & $4\times4$ & $3\times3$ & $7\times7$ \\
$k=1$ & $4\times4$ & $3\times3$ & $7\times7$ \\
\bottomrule
\end{tabular}
\end{table}

\paragraph{Overlapping predictions.}
The last stage maps each of the $7 \times 7$ finest queries to a $3\times3$ block of points with a linear projection and pixel shuffling, where every point has its own confidence. The $441$ predictions therefore fall on $225$ distinct pixels, each of which receives one, two, or four candidates.
During training, we supervise all $441$ candidates with \mainEqLoss, each against the ground truth of its own pixel.
At inference, a sparse query returns the prediction at the patch center, which has a single candidate.
For dense reconstruction, every pixel $\mathbf{x}$ keeps its most confident candidate:
\begin{equation}
\hat{\mathbf{p}}_{s\to t}(\mathbf{x})=\hat{\mathbf{p}}^{\,j^\star}_{s\to t},\qquad
j^\star=\operatorname*{arg\,max}_{j\in\mathcal{C}(\mathbf{x})} c_j,
\label{eq:supp_select}
\end{equation}
where $\mathcal{C}(\mathbf{x})$ is the set of candidates located at $\mathbf{x}$ and $c_j$ is the confidence of candidate $j$.
\section{Analysis of Encoder}
\label{sec:supp_da3}

\begin{table}[t]
\centering
\caption{\textbf{Static reconstruction of DA3 and \omegaModel on the WorldTrack datasets.} We evaluate the depth predicted by the two pretrained models on the first $64$ frames of each clip, which corresponds to the static case $s=t$. Ground truth is the depth of the visible tracked points. DA3 is clearly more accurate on ADT and PO, whereas the two models are close on PStudio and DR.}
\label{tab:backbone}
\begin{adjustbox}{max width=\columnwidth}
\setlength{\tabcolsep}{3pt}
\renewcommand{\arraystretch}{1.07}
\begin{tabular}{@{}lcccccccc@{}}
\toprule[1.2pt]
& \multicolumn{2}{c}{\textbf{ADT}} & \multicolumn{2}{c}{\textbf{PO}} & \multicolumn{2}{c}{\textbf{PStudio}} & \multicolumn{2}{c}{\textbf{DR}} \\
\cmidrule(lr){2-3} \cmidrule(lr){4-5} \cmidrule(lr){6-7} \cmidrule(l){8-9}
Method & AbsRel$\downarrow$ & $\delta_{1.25}\uparrow$ & AbsRel$\downarrow$ & $\delta_{1.25}\uparrow$ & AbsRel$\downarrow$ & $\delta_{1.25}\uparrow$ & AbsRel$\downarrow$ & $\delta_{1.25}\uparrow$ \\
\midrule[0.7pt]
DA3 & \textbf{0.046} & \textbf{96.2} & \textbf{0.056} & \textbf{95.7} & 0.033 & 99.6 & 0.065 & 94.5 \\
\omegaModel & 0.097 & 96.0 & 0.082 & 91.5 & \textbf{0.027} & \textbf{99.7} & \textbf{0.053} & \textbf{96.3} \\
\bottomrule[1.2pt]
\end{tabular}
\end{adjustbox}
\end{table}

\paragraph{\omegaModel checkpoint.}
In the main paper, we used a pretrained encoder from the publicly available 1B \omegaModel checkpoint~\citep{wang26vggt-omega}. We have confirmed with the authors of \omegaModel that none of our evaluation datasets were used to train this checkpoint, ruling out potential data leakage during encoder pretraining.

\paragraph{ADT exposure of DA3.}
Several unified models in \mainTabTrack build on the pretrained DA3~\citep{lin25depth}, which lists Aria Digital Twin~\citep{pan23aria} among its training datasets. Therefore, the ADT clips of WorldTrack are not in an unseen domain for these models, even when their own training sets exclude ADT. In contrast, ADT was excluded from the training of the \omegaModel encoder (confirmed with the authors) used by our \method.
For this reason, \mainTabTrack shows the ADT results of DA3-based methods in gray and does not rank them (\mainSecDynamic).

\begin{table}[t]
\centering
\small
\caption{\textbf{\method with different encoders on WorldTrack.} We report APD on the four datasets and their average. The two models share the SDP head, the training data, and the ablation schedule of \mainSecAblation, and differ only in the pretrained encoder.}
\label{tab:supp_da3}
\setlength{\tabcolsep}{7pt}
\begin{tabular}{@{}lccccc@{}}
\toprule
& \multicolumn{5}{c}{WorldTrack APD $\uparrow$} \\
\cmidrule(l){2-6}
Encoder & ADT & DR & PO & PS & Avg. \\
\midrule
DA3 & \textbf{87.12} & \textbf{85.91} & 82.55 & 74.05 & 82.41 \\
\rowcolor{nexusgray}
\omegaModel (default) & 85.73 & 85.50 & \textbf{82.91} & \textbf{77.74} & \textbf{82.97} \\
\bottomrule
\end{tabular}
\end{table}

\paragraph{Static reconstruction on WorldTrack.}
To shed more light on the differences between these two backbones, we evaluate the depth predicted by the pretrained DA3-Giant and \omegaModel on the four WorldTrack datasets, \ie the static case $s=t$ (\cref{tab:backbone}). On ADT, DA3 reaches about half the AbsRel of \omegaModel ($0.046$ \vs $0.097$), and on PointOdyssey its AbsRel is about a third lower ($0.056$ \vs $0.082$). Notably, around $75\%$ of the ground-truth points in ADT are static or nearly static (motion less than 5 cm). Therefore, this difference in static reconstruction accounts for the gap between \method and the DA3-based ARROW~\citep{fradlin26arrow} on ADT in \mainTabTrack. On Panoptic Studio and Dynamic Replica, in contrast, the two encoders are close, so the encoder has little influence on the comparison there. On the three datasets other than ADT, \method exceeds ARROW in overall APD and EPE (\mainTabTrack), which suggests that its lower accuracy on ADT stems from the encoder rather than from the SDP head.

\paragraph{Replacing the encoder.}
To examine the role of the encoder directly, we also train \method with the DA3 encoder in place of \omegaModel. We use the public DA3-Giant model with its native $14$-pixel patches at an input resolution of $504$ pixels, and connect its multi-scale features to the same SDP head.
The SDP head with its $15\times15$ patch, the losses, the training data, and the schedule are unchanged. \cref{tab:supp_da3} compares the two encoders on the four datasets of WorldTrack.
With the DA3-Giant encoder, \method achieves a higher APD on ADT, which is consistent with the aforementioned exposure of DA3 to this dataset.
In this context, ADT is an in-distribution test set for DA3-based approaches, whereas it is out of distribution for \method with \omegaModel.
This supports our choice to exclude DA3-based approaches from the ranking on ADT in \mainTabTrack for a fair comparison.
Moreover, \omegaModel yields a higher average APD on WorldTrack, so we adopt it as the default encoder.

% -----------------------------------------------------------------------------------------------------
\section{Additional Efficiency Results}
\label{sec:supp_efficiency}

\begin{table}[t]
\centering\small
\caption{\textbf{Computational cost.} Parameters, FLOPs, and peak GPU memory are measured under the same setup as \mainFigTime. (a): $128$ queries over $64$ target timesteps; (b): $230$K points tracked over $64$ frames. The results include both encoding and decoding.}
\label{tab:supp_cost}
\setlength{\tabcolsep}{5pt}
\resizebox{\columnwidth}{!}{%
\begin{tabular}{@{}llccc@{}}
\toprule
Setting & Method & Params (M) & FLOPs (T) & Memory (GB) \\
\midrule
\multirow{3}{*}{\shortstack[l]{(a)}}
 & V-DPM~\citep{sucar26v-dpm} & 1661.5 & 85,085 & 51.8 \\
 & 4RC~\citep{luo264rc} & 1520.1 & 1,262 & 20.2 \\
 & \cellcolor{nexusgray}\method & \cellcolor{nexusgray}1164.7 & \cellcolor{nexusgray}486 & \cellcolor{nexusgray}10.9 \\
\midrule
\multirow{3}{*}{\shortstack[l]{(b)}}
 & OpenD4RT~\citep{opend4rt2026} & 1162.4 & 6,420 & 11.4 \\
& ARROW~\citep{fradlin26arrow} & 1321.5 & 55,340 & 14.9 \\
 & \cellcolor{nexusgray}\method & \cellcolor{nexusgray}1164.7 & \cellcolor{nexusgray}966 & \cellcolor{nexusgray}12.4 \\
\bottomrule
\end{tabular}}
\end{table}

\begin{table*}[t]
\centering\small
\caption{\textbf{Training datasets.} \emph{\#\,Scenes} counts the scenes or clips for training. \emph{Weight} is the sampling probability of a dataset in percent. \emph{Depth} denotes the auxiliary depth loss, \emph{Point} the point loss, and $\nabla$ the corresponding spatial-gradient losses. \emph{Frame step} lists the strides between consecutive input frames, one of which is drawn at random.}
\label{tab:supp_datasets}
\setlength{\tabcolsep}{5.5pt}
\begin{tabular}{@{}llrrrccccc@{}}
\toprule
 & & & & & \multicolumn{4}{c}{Supervision} & \\
\cmidrule(lr){6-9}
Dataset & Scene type & \#\,Scenes & \#\,Frames & Weight & Depth & Point & $\nabla$Depth & $\nabla$Point & Frame step \\
\midrule
ScanNet++~\citep{yeshwanth23scannet} & static & 219 & 61K & 3.00 & \checkmark & \checkmark & -- & -- & 1 \\
BlendedMVS~\citep{yao20blendedmvs} & static & 497 & 114K & 2.00 & \checkmark & \checkmark & -- & -- & 1 \\
TartanAir~\citep{wang20tartanair} & static & 369 & 307K & 1.00 & \checkmark & \checkmark & \checkmark & \checkmark & 1--4 \\
MVS-Synth~\citep{huang18deepmvs} & static & 119 & 12K & 1.00 & \checkmark & \checkmark & \checkmark & \checkmark & 1--4 \\
WildRGB-D~\citep{xia24rgbd} & static & 2,243 & 224K & 1.25 & \checkmark & \checkmark & -- & -- & 1--4 \\
DL3DV~\citep{ling23dl3dv-10k} & static & 6,347 & 2.2M & 1.75 & \checkmark & \checkmark & -- & -- & 1--4 \\
Hypersim~\citep{roberts21hypersim} & static & 586 & 57K & 4.00 & \checkmark & \checkmark & \checkmark & \checkmark & 1--4 \\
Mid-Air~\citep{fonder19mid-air} & static & 192 & 424K & 1.25 & \checkmark & \checkmark & \checkmark & \checkmark & 1--4 \\
Structured3D~\citep{zheng2020structured3d} & static & 14,518 & 60K & 2.50 & \checkmark & \checkmark & \checkmark & \checkmark & 1 \\
Aria Synthetic Environments~\citep{avetisyan2024scenescript} & static & 9,935 & 5.8M & 2.25 & \checkmark & \checkmark & -- & -- & 1--4 \\
\midrule
Waymo~\citep{sun20scalability} & dynamic & 798 & 158K & 3.00 & \checkmark & \checkmark & -- & -- & 2 \\
nuScenes~\citep{caesar2020nuscenes} & dynamic & 4,189 & 168K & 3.00 & \checkmark & \checkmark & -- & -- & 1 \\
Dynamic Replica~\citep{karaev23dynamicstereo} & dynamic & 481 & 144K & 8.00 & \checkmark & \checkmark & \checkmark & -- & 1--4 \\
Kubric~\citep{greff22kubric} & dynamic & 24,150 & 931K & 8.00 & -- & \checkmark & -- & \checkmark & 1--3 \\
SynthVerse~\citep{zhao26synthverse} & dynamic & 4,076 & 2.4M & 4.00 & \checkmark & \checkmark & \checkmark & \checkmark & 2, 4, 6 \\
PointOdyssey~\citep{zheng23pointodyssey} & dynamic & 108 & 204K & 15.00 & \checkmark & \checkmark & -- & \checkmark & 2, 4, 6, 8 \\
Syn4D~\citep{jiang26syn4d} & dynamic & 9,314 & 2.3M & 22.50 & \checkmark & \checkmark & \checkmark & \checkmark & 1--6 \\
Stereo4D~\citep{jin24stereo4d,zhang2026molmomotion} & dynamic & 20,320 & 2.2M & 7.50 & -- & \checkmark & -- & -- & 1 \\
OmniWorld-Game~\citep{zhou26omniworld} & dynamic & 10,509 & 1.6M & 5.00 & \checkmark & \checkmark & \checkmark & -- & 1--2 \\
Spring~\citep{mehl23spring} & dynamic & 35 & 5K & 1.00 & \checkmark & \checkmark & \checkmark & -- & 1--2 \\
VKITTI2~\citep{cabon20virtual,gaidon16virtual} & dynamic & 80 & 26K & 1.00 & \checkmark & \checkmark & -- & -- & 1--2 \\
Schlepp~\citep{engstler2026schlepp} & dynamic & 2,055 & 1.7M & 2.00 & -- & \checkmark & -- & -- & 1--4 \\
\bottomrule
\end{tabular}
\end{table*}

\paragraph{Computational cost.}
\mainFigTime of the main paper compares methods by inference speed. We provide a more comprehensive efficiency analysis in \cref{tab:supp_cost}, reporting the number of parameters, the floating-point operations (FLOPs) of a complete forward pass, and the peak GPU memory. We keep the setup of \mainFigTime, using $64$ frames at $512\times512$ ($256\times256$ for OpenD4RT), one GH200 GPU, and a chunk size of $256$ queries for the query-based methods. In setting (a), \method requires $486$T FLOPs, $2.6\times$ fewer than 4RC and $175\times$ fewer than V-DPM. These full-frame models have to decode a dense pointmap for every target timestep. In contrast, \method supports decoding only the queried points, resulting in substantially higher computational efficiency. In setting (b), \method requires $966$T FLOPs, $6.6\times$ fewer than OpenD4RT and $57\times$ fewer than ARROW. This efficiency stems from our SDP head, which predicts $225$ points from a single root query, sharing computation across neighboring locations. Recall that OpenD4RT processes $256\times256$ inputs, following the setup in D4RT, which accounts for the lower memory consumption.

% -----------------------------------------------------------------------------------------------------

\section{AdaLN in Target Attention}
\label{sec:supp_ablation}
% \label{sec:supp_adaln}

\begin{table}[t]
\centering\small
\caption{\textbf{Ablation of AdaLN in target attention.} w/o AdaLN indicates a variant where the cross-attention attends to the target features without camera-conditioned modulation.}
\label{tab:supp_adaln}
\begin{adjustbox}{max width=\columnwidth}
\setlength{\tabcolsep}{7pt}
\begin{tabular}{@{}lcccc@{}}
\toprule
& \multicolumn{2}{c}{WorldTrack} & Pointmap & Depth \\
\cmidrule(lr){2-3}\cmidrule(lr){4-4}\cmidrule(l){5-5}
 & APD All $\uparrow$& APD Dyn. $\uparrow$ & CD $\downarrow$ & AbsRel $\downarrow$ \\
\midrule
w/o AdaLN & \textbf{83.00} & 80.90 & 0.0159 & \textbf{0.0245} \\
\rowcolor{nexusgray}
with AdaLN & 82.97 & \textbf{81.34} & \textbf{0.0155} & \textbf{0.0245} \\
\bottomrule
\end{tabular}
\end{adjustbox}
\end{table}

Target attention reads features that the encoder expresses in the target camera, whereas the SDP head decodes points in the source camera. \method bridges the two frames by modulating the target features with AdaLN conditioned on the source and target camera tokens, as in \mainEqAdaLN. To measure the effect of this conditioning, we train a variant that removes it, \ie sets $\boldsymbol{\gamma}^{s,t}_k=\boldsymbol{\beta}^{s,t}_k=\mathbf{0}$, so that the cross-attention of \mainEqAttn attends to $\mathrm{LN}(\mathbf{F}^t_k)$ and receives no information about the relative camera pose. \cref{tab:supp_adaln} lists WorldTrack APD on all available tracks (APD All) and dynamic tracks (APD Dyn.), together with CD for multi-view reconstruction and AbsRel for depth estimation. Removing AdaLN leaves APD over all tracks and AbsRel almost unchanged ($83.00$ \vs $82.97$, and $0.0245$ for both), but lowers APD on dynamic tracks from $81.34$ to $80.90$ and increases CD from $0.0155$ to $0.0159$. Therefore, we include AdaLN in our \method to enhance the performance.

\section{Dataset Clarifications}
\label{sec:supp_data}

\subsection{Dataset Configuration}
\label{sec:supp_datasets}

\cref{tab:supp_datasets} details the training datasets listed in \mainSecSetup.

\paragraph{Sampling.}
Every training clip is drawn from a single dataset, which is chosen with a probability proportional to its weight. In total, the static datasets and the dynamic datasets receive $20\%$ and $80\%$ of the weight, respectively. The frames of a clip are then sampled with a stride drawn at random from the frame steps of its dataset.

\paragraph{Supervision.}
Across all datasets, we supervise 3D point predictions using \mainEqLoss, together with camera-parameter supervision. The auxiliary depth loss is applied wherever reliable depth annotations are available except for Kubric. Specifically, Stereo4D and Schlepp provide only 3D tracks and are therefore excluded from depth supervision. We also exclude Kubric, whose depth annotations have been reported as occasionally unreliable~\citep{wang26vggt-omega}. The spatial-gradient losses on depth and 3D points are selectively enabled according to the quality of ground-truth annotations in each dataset.

\paragraph{Static datasets.}
In a static scene, the 3D position of a source pixel is the same at every target time.
We therefore unproject the source depth with the ground-truth camera and use the resulting point as the target for all target frames.

\paragraph{Optical flow.}
VKITTI2 and Spring provide optical flow instead of tracks.
We chain the flow between adjacent frames, discard a track where the forward and backward flows are inconsistent, and unproject the remaining positions with the ground-truth depth and cameras. We disable the point supervision when the points are occluded.

\paragraph{LiDAR and 3D boxes.}
Waymo and nuScenes provide LiDAR points and annotated 3D boxes of rigid objects. We take the LiDAR points observed in the source frame as source geometry. A point inside a box moves rigidly with the pose of that box over time, and all other points are treated as static.

\paragraph{Pseudo tracks.}
For OmniWorld-Game, we lift 2D pseudo-annotated point tracks~\citep{harley25alltracker} to 3D with the ground-truth depth and cameras.

\subsection{Dynamic Replica and PointOdyssey}
\label{sec:supp_drpo}
For PointOdyssey, we train on the official training split only, and the $50$ WorldTrack clips come from eight scenes of the official test split.
For Dynamic Replica, we also train on the official training split only. Therefore, no evaluation scene of either dataset is seen during training.
Notably, dynamic datasets with accurate 3D motion annotations are far more costly to obtain than static ones, so publicly available dynamic datasets remain scarce. Consequently, PointOdyssey and Dynamic Replica have been widely adopted for training existing methods, including SpatialTrackerV2, St4RTrack, Point4D, TrackEverything, Any4D, D4RT, 4RC, OmniX, SM4RT, and ARROW. We follow this common setup and add these two datasets to our training mixture.

% -----------------------------------------------------------------------------------------------------
\section{Limitations}
\label{sec:supp_limitations}

\paragraph{Independent queries.}
Each root query is decoded independently of the others (\mainSecSDP).
This keeps predictions independent of the query set, but it also means that nothing enforces agreement between neighboring patches.
Dense reconstructions can thus show small discontinuities at patch boundaries. We leave this for future work.

\paragraph{Driving scenes.}
On DriveTrack, \method is less accurate than D4RT (\mainTabTap).
Our public training data have limited coverage of driving scenes. The tracks that we derive from LiDAR and rigid boxes for these scenes (\cref{sec:supp_datasets}) are sometimes noisy and do not capture non-rigid motion such as pedestrians. Adapting our \method to autonomous driving scenarios is a promising direction for future work.

\paragraph{Global context.} Unlike D4RT and ARROW, which explicitly attend to features from all input frames, our target attention accesses only the requested target-frame features. This substantially reduces computational cost while retaining global scene context implicitly aggregated by the encoder. However, such implicit aggregation may not fully preserve information from individual observations, potentially affecting temporal consistency across target times. Future work will explore efficient ways to explicitly incorporate global context into the query decoder.